\documentclass[letterpaper]{article} 
\usepackage{aaai2027}  
\usepackage[hyphens]{url}  
\usepackage{graphicx} 
\usepackage{natbib}  
\usepackage{caption} 
\usepackage{amsmath,amssymb,amsfonts,amsthm}
\usepackage{algorithm}
\usepackage{algorithmic}
\usepackage{array}
\usepackage{tabularx}
\usepackage{booktabs}
\usepackage{xcolor}
\usepackage{colortbl}
\usepackage{bm}
\usepackage{xspace}
\usepackage{cleveref}
\usepackage{multirow}

\theoremstyle{plain}
\newtheorem{theorem}{Theorem}
\newtheorem{proposition}[theorem]{Proposition}

\newcommand{\ourmethod}{{\textbf{\texttt{SST}}}\xspace}

\title{Oblivion-Resistant Continual Model Merging via Streaming Subspace Tracking}
\author{
    Yuxin Wu\textsuperscript{\rm 1},
    Hongteng Xu\textsuperscript{\rm 1,\rm 2,\rm 3}\corresponding
}
\affiliations{
    \textsuperscript{\rm 1}Gaoling School of Artificial Intelligence, Renmin University of China\\
    \textsuperscript{\rm 2}Beijing Key Laboratory of Research on Large Models and Intelligent Governance\\
    \textsuperscript{\rm 3}Engineering Research Center of Next-Generation Intelligent Search and Recommendation, MOE\\
    yuxinwu@ruc.edu.cn, hongtengxu@ruc.edu.cn
}

\begin{document}

\maketitle

\begin{abstract}
Continual model merging aims to merge multiple task-specific models in a streaming manner, yielding a merged model that achieves strong overall performance across all tasks.
However, existing methods often suffer from the \emph{task oblivion issue} --- the accuracy on early arrivals collapses as later task-specific models are merged.
In this study, we propose an oblivion-resistant continual merging method called \emph{Streaming Subspace Tracking (SST)} to overcome this issue.
In a ``Merging-then-Reconstruction'' framework, SST maintains a shared cumulative task vector and task-specific compact state matrices for each parameter matrix.
When a new model arrives, SST updates these rank-$r$ subspaces of the cumulative task vector and transforms all previously stored state matrices so that their represented task-specific components remain consistent with the updated shared components, allowing early task vectors to be reconstructed with lower error.
Comprehensive experiments show that SST outperforms existing methods consistently and significantly in continual model merging scenarios.
\end{abstract}

\begin{links}
    \link{Code}{https://github.com/starswithoutwords/sst-merge}
\end{links}

\section{Introduction}\label{sec:intro}
Model merging aims to combine task-specific models into a single model without retraining or accessing the original tasks~\cite{wortsman2022model,matena2022merging,ilharco2023editing,yadav2024ties}, achieving encouraging performance and efficiency in multi-task learning.
Recently, this technique has been applied to a harder continual learning scenario in which task-specific models arrive sequentially~\cite{tang2025opcm,yang2025dop,qiu2026nufilt}.
In such a scenario, continual model merging needs to incorporate every new task while maintaining the performance in all previously merged tasks in a data-free way. 

Currently, a commonly-used promising model merging strategy, represented by TALL Mask~\cite{wang2023tall} and EMR-Merging~\cite{huang2024emr}, first merges task vectors (i.e., the parameter residues between task-specific models and the common pretrained model) into shared components and then reconstructs task-specific models in various ways during inference. 
This strategy leads to a ``Merging-then-Reconstruction'' framework, which preserves task identity and achieves strong performance. 
However, when tasks and corresponding models arrive sequentially, this strategy suffers from a \emph{task oblivion issue}: 
Task-specific components retained for an early task are estimated to interact with the shared components available at its arrival, but later merges change those shared components, so the retained information no longer reconstructs the same task vector well. 

\begin{figure}[t]
\centering
\includegraphics[width=\columnwidth]{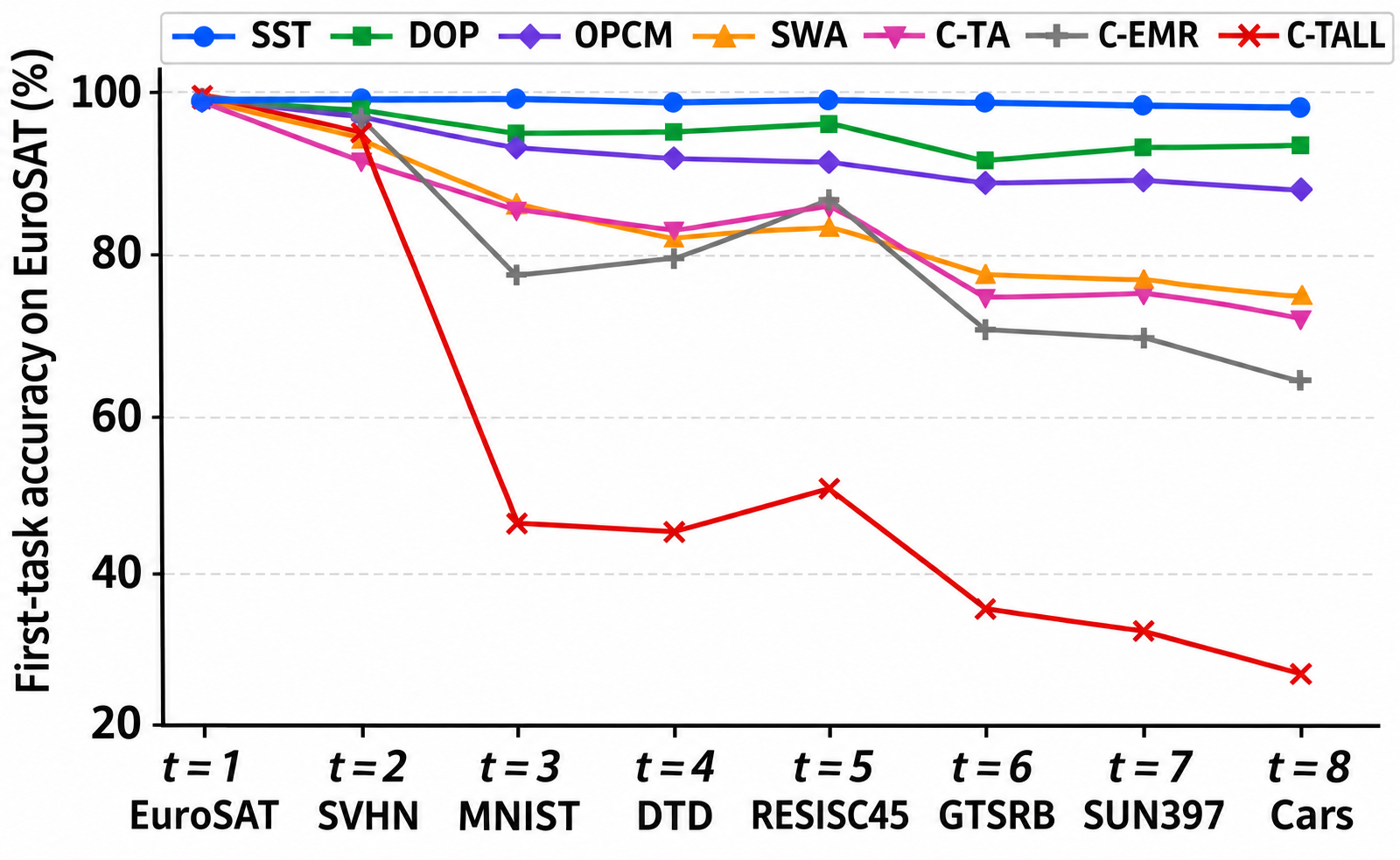}
\caption{An illustration of the superiority of \ourmethod on the canonical eight-task continual merging benchmark~\cite{ilharco2023editing,tang2025opcm}.}
\label{fig:intro}
\end{figure}

In this study, we propose \emph{Streaming Subspace Tracking (\ourmethod)} to achieve oblivion-resistant continual model merging. 
In particular, \ourmethod extends the ``Merging-then-Reconstruction'' framework to the continual model merging scenario.
For each parameter matrix, \ourmethod maintains a cumulative task vector matrix, its rank-$r$ principal left and right singular matrices, and compact task-specific state matrices. 
For each task-specific model, the corresponding state matrix stores the low-rank projection of its task vector matrix in the subspace defined by the singular matrices. 
When a new task-specific model arrives, \ourmethod updates the cumulative task vector matrix, recomputes the singular matrices to track the change of the subspace.
Given the updated singular matrices, \ourmethod then applies a projection-based transformation to every earlier state matrix, preserving the domain knowledge of early arrivals.
During inference, each task vector is reconstructed from an isotropically calibrated cumulative component and its transformed state matrix in closed form, without task data or test-time optimization.

Essentially, \ourmethod jointly updates the shared subspace and task-specific state matrices, which mitigates reconstruction errors as the shared subspace evolves.
In addition, we analyze the time and space complexity of \ourmethod and verify its computational efficiency.
Experiments on various continual model merging tasks demonstrate the effectiveness of our method.
Across three CLIP backbones and stream lengths $K\!\in\!\{8,14,20\}$, \ourmethod\ achieves a 9-cell mean accuracy of $\mathbf{89.01\%}$, outperforming the strongest data-free baseline NUFILT~\cite{qiu2026nufilt} and the auxiliary-data method MINGLE~\cite{qiu2025mingle}.
It also attains the highest 9-cell mean backward transfer among all compared methods.
A typical experimental result is shown in \Cref{fig:intro}: After merging eight task-specific models sequentially, \ourmethod achieves $98.3\%$ accuracy on the first task, whereas its competitors suffer varying degrees of performance degradation.

\section{Related Work}\label{sec:related-work}
Classic model merging methods merge task-specific models into a single model. 
Weight averaging~\cite{wortsman2022model} and RegMean~\cite{jin2023regmean,nguyen2025regmean++} merge parameters directly, while Task Arithmetic~\cite{ilharco2023editing}, TIES-Merging~\cite{yadav2024ties}, AdaMerging~\cite{yang2024adamerging}, and WUDI-Merging~\cite{cheng2025wudi} operate on task vectors through arithmetic composition, sign conflict resolution, or learned combination weights, respectively. 
Spectrum-based methods further exploit low-rank structure: TSV-M~\cite{gargiulo2025tsv} aligns singular directions, ISO-C~\cite{marczak2025isomerging} calibrates the shared spectrum, and ISO-CTS~\cite{marczak2025isomerging} leverages common and task-specific subspaces. 
These approaches are compact at inference because all tasks share one parameter set, but task-specific information is lost in general, leading to severe task oblivion issues in continual learning.

Recently, some methods preserve multiple task-specific models and "compose" them by constructing a Mixture-of-Expert (MoE) architecture instead of merging them, e.g., WEMoE~\cite{tang2024wemoe}, E-WEMoE~\cite{shen2026ewemoe}, and SMILE~\cite{tang2024smile}. 
Because the task-specific knowledge is preserved by each expert, such MoE-based methods can often mitigate the task oblivion issue. 
Alternatively, the ``Merging-then-Reconstruction'' framework merges task vectors into a shared component while retaining compact task-specific information in the inference phase. 
When reconstructing task vectors from the shared component, TALL Mask~\cite{wang2023tall} applies a task-specific binary mask and EMR-Merging~\cite{huang2024emr} augments the mask with rescaling. 

Continual model merging receives task-specific models sequentially and cannot revisit discarded arrivals. 
Focusing on this task, OPCM~\cite{tang2025opcm} projects each new vector onto directions orthogonal to preceding tasks, DOP~\cite{yang2025dop} balances stability and plasticity through discounted projections, and NUFILT~\cite{qiu2026nufilt} filters updates through a null space derived from previously merged information. 
These methods reduce interference in a single merged model, but they cannot reconstruct a task-specific model for each earlier task. 
Conversely, existing ``Merging-then-Reconstruction'' methods~\cite{wang2023tall,huang2024emr} retain task-specific information but estimate it for a fixed collection of shared components. 
However, when a new model arrives, they update the shared components while leaving earlier task-specific components unchanged.
As a result, all above methods suffer from a task oblivion issue, which motivates the development of our method.

\section{Proposed Method}\label{sec:method}

Following prior continual merging work~\cite{tang2025opcm, yang2025dop, qiu2026nufilt}, we consider a shared pretrained model and a stream of task-specific models. 
For simplicity, we denote a pretrained parameter matrix as $\bm{\Theta}_0\in\mathbb{R}^{m\times n}$. 
At step $t$, a task-specific model arrives once through its task vector
\begin{equation}\label{eq:task-vector}
\bm{\Delta}_t=\bm{\Theta}_t-\bm{\Theta}_0,
\end{equation}
where $\bm{\Theta}_t$ denotes the task-specific parameter matrix corresponding to $\bm{\Theta}_0$ and $\bm{\Delta}_t$ represents the parameter update learned for the task $t$ relative to $\bm{\Theta}_0$~\cite{ilharco2023editing}. 

\begin{figure*}[!tpb]
\centering
\includegraphics[width=\textwidth]{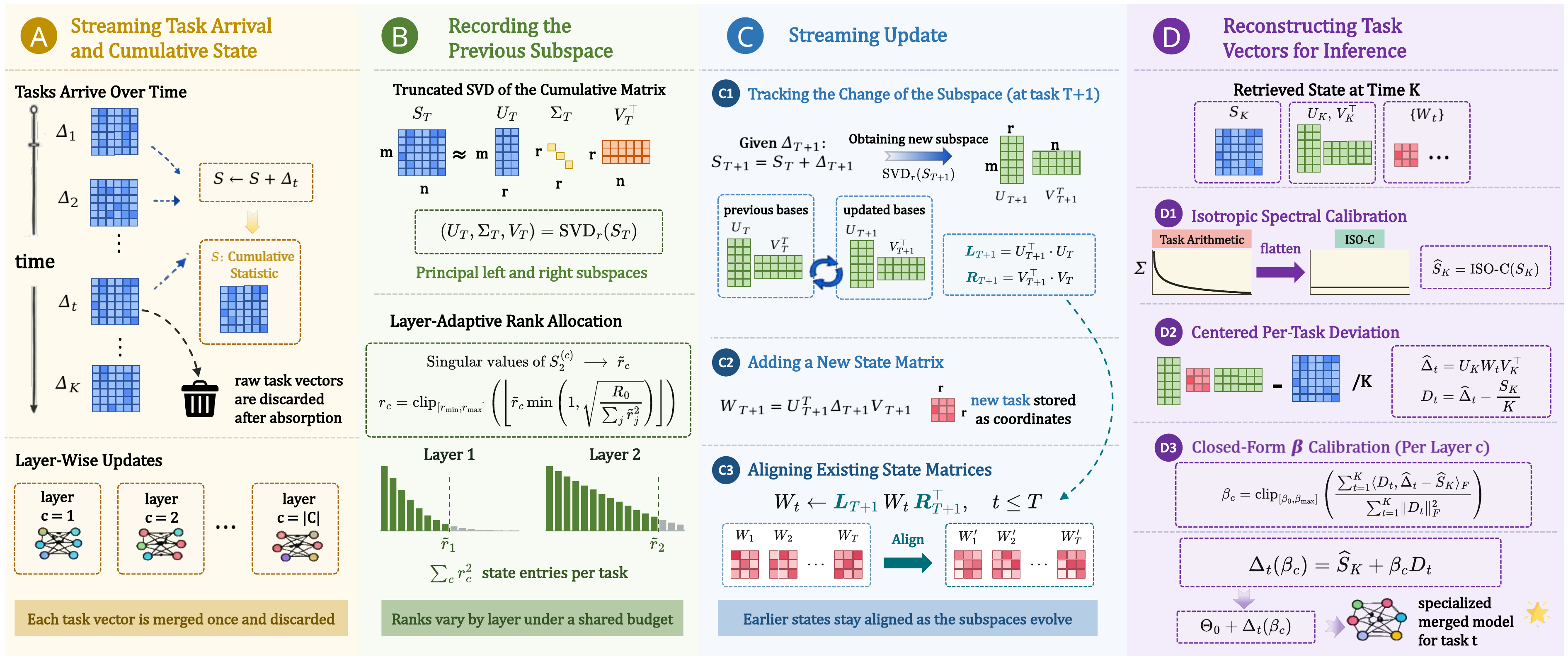}
\caption{Overview of \ourmethod.
\textbf{(A)} Each arriving task vector is absorbed into a layer-wise cumulative matrix $\bm S$ and then discarded.
\textbf{(B)} The leading singular vectors of $\bm S$ define the principal left and right singular subspaces, with a layer-adaptive rank schedule computed at the second arrival and fixed thereafter.
\textbf{(C)} When $\bm\Delta_{T+1}$ arrives, \ourmethod\ updates the cumulative matrix and its principal subspaces, stores the new task as a compact state matrix $\bm W_{T+1}$, and aligns all earlier state matrices through the changes in the left and right subspaces.
\textbf{(D)} At inference, an isotropically calibrated cumulative
component is combined with the centered task-specific deviation recovered from the aligned state matrix, producing a specialized model in closed form without task data or test-time optimization.
}
\label{fig:framework}
\end{figure*}

In the ``Merging-then-Reconstruction'' framework, a continual model merging method represents each merged model by a \textit{shared component} and a set of \textit{task-specific components} and updates the components sequentially. 
The merged model should maintain high overall performance across various tasks over time, showing strong task oblivion resistance.
Notably, after any step $T$, early task vectors $\{\bm{\Delta}_t\}_{t\leq T}$ have been discarded and no training samples are available for test-time optimization.
\textbf{Therefore, the key point of oblivion-resistant continual merging is reconstructing the task vectors with a high precision from the merged model,} which results in our streaming subspace tracking method shown in \Cref{fig:framework}.

\subsection{Streaming Subspace Tracking-based Merging}\label{sec:sst}

As aforementioned, after $T$ models (or equivalently, their task vectors) arrive, \ourmethod maintains a cumulative task vector and a set of task-specific state matrices, denoted as $\bm{S}_T=\sum_{t=1}^{T}\bm{\Delta}_t \in \mathbb{R}^{m\times n}$ and $\{\bm{W}_t \in \mathbb{R}^{r\times r}\}_{t=1}^{T}$, respectively. 
Here, all $T$ tasks reuse the cumulative task vector while each task $t$ has its specific state matrix $\bm{W}_t$, which compresses the task vector $\bm{\Delta}_t$ for computational efficiency and preserves its key information. 

When a new task vector $\bm{\Delta}_{T+1}$ arrives, we need to $i)$ ensure the model to fit the new task and $ii)$ reconstruct $\bm{\Delta}_t$ based on $\bm{W}_t$ and $\bm{S}_T$ for each $t\in\{1,...,T\}$.
To achieve these two aims, \ourmethod is implemented as the following steps.

\paragraph{1) Recording the previous subspace} 
Given $\bm{S}_T$, we first obtain its rank-$r$ principal left and right singular matrices, denoted as $\{\bm{U}_T=[\bm{u}_{1,T},...,\bm{u}_{r,T}]\in\mathbb{R}^{m\times r},\bm{V}_T=[\bm{v}_{1,T},...,\bm{v}_{r,T}]\in\mathbb{R}^{n\times r}\}$, by SVD:
\begin{equation}\label{eq:svd_r}
    \bm{U}_T, \bm{\Sigma}_T,\bm{V}_T=\mathrm{SVD}_{r}(\bm S_T).
\end{equation}
where $\mathrm{Span}\{\bm u_{i,T}\bm v_{j,T}^{\top}\}_{i,j=1}^{r}$ is treated as the subspace constructed by the $T$ arrival tasks. 

\paragraph{2) Tracking the change of the subspace}
Given $\bm{\Delta}_{T+1}$, we can update the cumulative task vector and obtain the new subspace by
\begin{equation}\label{eq:update_suv}
\begin{aligned}
    &\bm{S}_{T+1}=\bm{S}_T + \bm{\Delta}_{T+1},\\
    &\bm{U}_{T+1},\bm{\Sigma}_{T+1},\bm{V}_{T+1}=\mathrm{SVD}_{r}(\bm S_{T+1}).
\end{aligned}
\end{equation}
The difference between the current and previous singular matrices is captured by
\begin{equation}\label{eq:rotation}
\begin{aligned}
    \bm L_{T+1}=\bm U_{T+1}^\top\bm U_{T},\quad
    \bm R_{T+1}=\bm V_{T+1}^\top\bm V_{T}.
\end{aligned}
\end{equation}
These two matrices track the change of the subspace, which are useful to align the task-specific state matrices.

\paragraph{3) Adding a new state matrix}
The state matrix corresponding to the task $T+1$ is created by
\begin{equation}\label{eq:get_w_new}
    \bm{W}_{T+1}=\bm{U}_{T+1}^{\top}\bm{\Delta}_{T+1}\bm{V}_{T+1}.
\end{equation}

\paragraph{4) Aligning existing state matrices}
Notably, for early arrival tasks, their task vectors $\{\bm{\Delta}_t\}_{t=1}^{T}$ cannot be reconstructed well by their current state matrices because the subspace has been changed: given $\{\bm{U}_{T+1},\bm{V}_{T+1}\}$, $\bm{U}_{T+1}\bm{W}_{t}\bm{V}_{T+1}^{\top}$ leads to another rank-$r$ approximation of $\bm{\Delta}_t$ for $t=1,...,T$.
For a fixed rank, under the following assumption, we can demonstrate that \textbf{unaligned state matrices are likely to cause larger reconstruction errors.}
\begin{itemize}
    \item For task $t$, if its state matrix $\bm{W}_t$ is unchanged after being created by~\Cref{eq:get_w_new} based on $\bm{\Delta}_t$, $\bm{U}_t$ and $\bm{V}_t$, we reconstruct $\bm{\Delta}_t$ as $\bm{U}_t\bm{W}_t\bm{V}_t^{\top}=\bm{U}_t\bm{U}_t^{\top}\bm{\Delta}_t\bm{V}_t\bm{V}_t^{\top}$.
    After merging $T$ tasks, the singular matrices become $\bm{U}_T$ and $\bm{V}_T$, and thus the reconstruction becomes $\bm{U}_T\bm{W}_t\bm{V}_T^{\top}=\bm{U}_T\bm{U}_t^{\top}\bm{\Delta}_t\bm{V}_t\bm{V}_T^{\top}$. 
    We have the following proposition.
    \begin{proposition}
        $\bm{S}_{T}$ merges more task vectors than $\bm{S}_t$ does, which implies that $\bm{\Delta}_t$ suffers from more interferences in $\bm{S}_{T}$.
        Therefore, we assume that the inner product $\langle\bm{U}_t^\top\bm{\Delta}_t\bm{V}_t,\,\bm{U}_T^\top\bm{\Delta}_t\bm{V}_T\rangle\leq\|\bm{U}_t^\top\bm{\Delta}_t\bm{V}_t\|_F^2$.
        In such a situation, we have
        \begin{eqnarray}
        \begin{aligned}
            &\|\bm{\Delta}_t-\bm{U}_T\bm{U}_t^{\top}\bm{\Delta}_t\bm{V}_t\bm{V}_T^{\top}\|_F^2\\
            \geq &\|\bm{\Delta}_t-\bm{U}_t\bm{U}_t^{\top}\bm{\Delta}_t\bm{V}_t\bm{V}_t^{\top}\|_F^2.
        \end{aligned}
        \end{eqnarray}
    \end{proposition}
\end{itemize}
To mitigate task oblivion, \ourmethod aligns existing state matrices based on the change of the subspace.
In particular, given $\{\bm{L}_{T+1},~\bm{R}_{T+1}\}$, we have
\begin{equation}\label{eq:update_w}
    \bm{W}_t\leftarrow \bm{L}_{T+1}\bm{W}_t\bm{R}_{T+1}^{\top},~\text{for}~t=1,...,T.
\end{equation}

\paragraph{Remark}
In \ourmethod, the setting of rank $r$ is important for the performance of our method: a larger $r$ allows for more accurate task-vector reconstruction but increases the storage cost.
For the $c$-th parameter matrix of size $m_c\times n_c$ in the target model, we denote its maximum rank as $r_{\max}=\min(m_c,n_c)$ and the cumulative task vector till the task $t$ as $\bm S_t^{(c)}$.
At the first arrival, we initialize the rank of each parameter matrix as $\max(1,\lfloor r_{\max}/8\rfloor)$.
At the second arrival, for each eligible parameter matrix, we determine a candidate rank $\tilde r_c$ by retaining at least a fraction $\eta$ of the singular-value sum of $\bm S_2^{(c)}$ and clipping the rank to $[r_{\min},r_{\max}]$.
Then, the rank associated with the parameter matrix is set as
\begin{equation}\label{eq:rank-schedule}
r_c=\mathrm{clip}_{[r_{\min},r_{\max}]}
\left(
\left\lfloor
\tilde r_c\min\left(1,\sqrt{\frac{R_0}{\sum_j\tilde r_j^2}}\right)
\right\rfloor
\right),
\end{equation}
where $R_0$ is the sum of the squared initial ranks over the eligible parameter matrices, and the summation is over the same matrices.
The resulting adaptive ranks are fixed thereafter.
More implementation details are provided in the appendix of the extended version.

\begin{algorithm}[t]
\caption{\ourmethod for continual model merging}
\label{alg:sst-update}
\begin{algorithmic}[1]
\REQUIRE Task vectors $\{\bm\Delta_t\}$.
\STATE Initialize $\bm S_1=\bm\Delta_1$. 
\STATE Obtain $(\bm U_1,\bm\Sigma_1,\bm V_1)
=\mathrm{SVD}_{r}(\bm S_1)$.
\STATE Initialize
$\bm W_1=\bm U_1^\top\bm\Delta_1\bm V_1$.
\FOR{$T=1,2,3,\ldots$}
    \STATE Receive $\bm\Delta_{T+1}$.
    \STATE Obtain the updated cumulative task vector:
    \STATE \hspace{1em}
    $\bm S_{T+1}=\bm S_T+\bm\Delta_{T+1}$.
    \STATE Obtain the updated rank-$r$ singular subspaces:
    \STATE \hspace{1em}
    $(\bm U_{T+1},\bm\Sigma_{T+1},\bm V_{T+1})
    =\mathrm{SVD}_{r}(\bm S_{T+1})$.
    \STATE Obtain the changes of the principal subspaces:
    \STATE \hspace{1em}
    $\bm L_{T+1}=\bm U_{T+1}^{\top}\bm U_T$.
    \STATE \hspace{1em}
    $\bm R_{T+1}=\bm V_{T+1}^{\top}\bm V_T$.
    \STATE Obtain the state matrix for the new task:
    \STATE \hspace{1em}
    $\bm W_{T+1}
    =\bm U_{T+1}^{\top}\bm\Delta_{T+1}\bm V_{T+1}$.
    \FOR{$t=1,\ldots,T$}
        \STATE Update the earlier state matrix:
        \STATE \hspace{1em}
        $\bm W_t\leftarrow
        \bm L_{T+1}\bm W_t\bm R_{T+1}^{\top}$.
    \ENDFOR
\ENDFOR
\end{algorithmic}
\end{algorithm}


\paragraph{Computational complexity.}
Algorithm~\ref{alg:sst-update} shows the core merging scheme of the proposed method.
After receiving a task vector of size $m\times n$, our method applies a dense SVD to the cumulative task vector and retains the leading $r$ singular vectors, which requires $\mathcal{O}(mn\min(m,n))$ operations.
For a fixed rank $r$, constructing the projection matrices and creating a new state matrix require $\mathcal{O}((m+n)r^2)$ and $\mathcal{O}(mnr)$ operations, respectively.
Updating $T$ earlier state matrices requires $\mathcal{O}(Tr^3)$ operations.
Therefore, the resulting per-arrival computational complexity is $\mathcal{O}(mn\min(m,n)+Tr^3)$.
After merging $T$ task vectors, the storage cost of the core merging scheme is $\mathcal{O}(mn+Tr^2)$, with only $\mathcal{O}(r^2)$ additional storage per task.
The stream-level computational analysis, full storage costs, and more analytical experiments are in the appendix of the extended version.

\subsection{Reconstructing Task Vectors for Inference}

After $T$ tasks have been merged, we can reconstruct the task vector of the task $t$ ($t\leq T$) by the following method.
Suppose that we need to deal with the task $t$ during inference.
Following ISO-C~\cite{marczak2025isomerging}, we apply isotropic spectral calibration to the cumulative task vector, i.e.,
\begin{equation}
\begin{aligned}
    \bm{U},\bm{\Sigma},\bm{V}=\mathrm{SVD}(\bm{S}_T),\quad
    \widehat{\bm{S}}_T=\frac{\mathrm{tr}(\bm{\Sigma})}{\min\{m,n\}}\bm{U}\bm{V}^{\top},
\end{aligned}
\end{equation}
where SVD denotes the thin singular value decomposition, and $\widehat{\bm{S}}_T$ becomes a cumulative task vector with balanced singular values.
Given $\bm{W}_t$, $\bm{U}$, and $\bm{V}$, we reconstruct the task vector for the task $t$ by
\begin{equation}
    \bm{\Delta}_t(\beta_c)=\widehat{\bm{S}}_T+\beta_c\Big(\underbrace{\bm{U}[:r]\bm{W}_t\bm{V}[:r]^{\top}}_{:=\widehat{\bm{\Delta}}_t}-\frac{1}{T}\bm{S}_T\Big),
\end{equation}
where $\bm{U}[:r]$ and $\bm{V}[:r]$ are submatrices of $\bm{U}$ and $\bm{V}$ corresponding to the top-$r$ singular values, $\beta_c\in[\beta_0,\beta_{\max}]$ is a layer-wise scaling parameter shared by all tasks, and $\beta_0$ and $\beta_{\max}$ are predefined thresholds.
Let $\bm{D}_t=\widehat{\bm{\Delta}}_t-\frac{1}{T}\bm{S}_T$.
We determine $\beta_c$ to minimize the least-squares error between the reconstructed and estimated task vectors.
For a nonzero denominator, we have
\begin{equation}
\begin{aligned}
    \beta_c
    &=\arg\min_{\beta\in[\beta_0,\beta_{\max}]}
    \sideset{}{_{t=1}^{T}}\sum\|\bm{\Delta}_t(\beta)-\widehat{\bm{\Delta}}_t\|_F^2\\
    &=\mathrm{clip}_{[\beta_0,\beta_{\max}]}
    \left(
    \frac{\sum_{t=1}^{T}\langle\bm{D}_t,\widehat{\bm{\Delta}}_t-\widehat{\bm{S}}_T\rangle_F}
    {\sum_{t=1}^{T}\|\bm{D}_t\|_F^2}
    \right).
\end{aligned}
\end{equation}
As a result, $\bm{\Theta}_0+\bm{\Delta}_t(\beta_c)$ is the model adapted to the task $t$.

\begin{table*}[!t]
\centering
\caption{Final average accuracy (\%) across three CLIP backbones and three stream lengths. Subscripts denote standard deviations across task orderings. ``Data'' follows~\cite{qiu2026nufilt}: \textsc{No}\,$=$\,data-free, \textsc{UL}\,$=$\,unlabeled samples, and \textsc{L}\,$=$\,labeled samples. Single-model and auxiliary-data results are taken from~\cite{qiu2026nufilt,qiu2025mingle,yang2025dop,pan2025otmf}. We highlight the \textbf{best} and \underline{second-best} results in each column; reference rows are excluded from ranking.}
\label{tab:main}
\small
\begin{tabular}{lcrrrrrrrrr|r}
\toprule
& & \multicolumn{3}{c}{\textbf{ViT-B/32}} & \multicolumn{3}{c}{\textbf{ViT-B/16}} & \multicolumn{3}{c}{\textbf{ViT-L/14}} & \\
\cmidrule(lr){3-5}\cmidrule(lr){6-8}\cmidrule(lr){9-11}
\textbf{Method} & \textbf{Data} & $K{=}8$ & $14$ & $20$ & $K{=}8$ & $14$ & $20$ & $K{=}8$ & $14$ & $20$ & \textbf{Avg.} \\
\midrule
\multicolumn{12}{l}{\textit{Reference methods}} \\
Pre-trained
& ---
& 48.1 & 56.9 & 55.6
& 55.4 & 62.0 & 59.8
& 64.9 & 69.1 & 65.6
& 59.71 \\
Individual models
& ---
& 90.4 & 89.3 & 89.8
& 92.4 & 91.3 & 91.6
& 94.3 & 93.4 & 93.5
& 91.78 \\
C.\ Fine-Tuning
& \textsc{L}
& 79.8 & 67.4 & 62.6
& 82.9 & 72.2 & 68.2
& 90.0 & 70.9 & 77.7
& 74.63 \\
\midrule
\multicolumn{12}{l}{\textit{Continual single-model methods (data-free)}} \\
SWA
& \textsc{No}
& 66.3$_{\text{0.0}}$ & 65.4$_{\text{0.0}}$ & 61.1$_{\text{0.0}}$
& 72.3$_{\text{0.0}}$ & 69.7$_{\text{0.0}}$ & 64.8$_{\text{0.0}}$
& 80.0$_{\text{0.0}}$ & 77.5$_{\text{0.0}}$ & 71.1$_{\text{0.0}}$
& 69.80 \\
C.\ TA
& \textsc{No}
& 67.5$_{\text{0.0}}$ & 66.5$_{\text{0.0}}$ & 60.0$_{\text{0.0}}$
& 77.1$_{\text{0.0}}$ & 70.9$_{\text{0.6}}$ & 64.2$_{\text{0.0}}$
& 82.1$_{\text{0.0}}$ & 77.9$_{\text{0.0}}$ & 70.3$_{\text{0.0}}$
& 70.72 \\
C.\ TIES
& \textsc{No}
& 49.0$_{\text{10.2}}$ & 66.2$_{\text{0.6}}$ & 59.9$_{\text{0.7}}$
& 66.8$_{\text{3.7}}$ & 70.5$_{\text{0.8}}$ & 63.0$_{\text{1.6}}$
& 64.3$_{\text{7.0}}$ & 78.0$_{\text{0.6}}$ & 68.3$_{\text{0.9}}$
& 65.11 \\
MagMax-Ind
& \textsc{No}
& 70.7$_{\text{0.0}}$ & 67.0$_{\text{0.0}}$ & 61.2$_{\text{0.0}}$
& 76.7$_{\text{1.8}}$ & 67.0$_{\text{0.0}}$ & 62.5$_{\text{0.0}}$
& 83.4$_{\text{0.0}}$ & 71.2$_{\text{0.0}}$ & 71.2$_{\text{0.0}}$
& 70.10 \\
KnOTS-TIES
& \textsc{No}
& 54.4$_{\text{6.9}}$ & 67.8$_{\text{0.4}}$ & 60.5$_{\text{1.4}}$
& 57.9$_{\text{8.4}}$ & 71.6$_{\text{0.3}}$ & 62.7$_{\text{1.1}}$
& 68.3$_{\text{5.7}}$ & 78.8$_{\text{0.3}}$ & 69.7$_{\text{0.8}}$
& 65.74 \\
TSV-M
& \textsc{No}
& 68.2$_{\text{4.8}}$ & 63.3$_{\text{4.8}}$ & 58.8$_{\text{3.3}}$
& 75.4$_{\text{4.0}}$ & 69.2$_{\text{3.1}}$ & 63.1$_{\text{1.3}}$
& 82.2$_{\text{3.6}}$ & 78.1$_{\text{3.6}}$ & 70.5$_{\text{1.2}}$
& 69.87 \\
WUDI-Merging
& \textsc{No}
& 74.7$_{\text{6.6}}$ & 67.0$_{\text{6.9}}$ & 63.7$_{\text{3.8}}$
& 81.0$_{\text{4.7}}$ & 75.0$_{\text{4.1}}$ & 69.6$_{\text{4.7}}$
& 87.5$_{\text{3.3}}$ & 84.2$_{\text{3.7}}$ & 78.1$_{\text{2.8}}$
& 75.64 \\
ISO-C
& \textsc{No}
& 71.7$_{\text{1.2}}$ & 73.2$_{\text{1.8}}$ & 67.6$_{\text{0.8}}$
& 78.5$_{\text{1.2}}$ & 79.7$_{\text{1.3}}$ & 73.0$_{\text{1.1}}$
& 86.9$_{\text{0.5}}$ & 86.9$_{\text{1.8}}$ & 80.9$_{\text{0.8}}$
& 77.60 \\
OPCM
& \textsc{No}
& 75.5$_{\text{0.5}}$ & 71.9$_{\text{0.3}}$ & 65.7$_{\text{0.2}}$
& 81.8$_{\text{0.3}}$ & 77.1$_{\text{0.5}}$ & 70.3$_{\text{0.2}}$
& 87.0$_{\text{0.4}}$ & 83.5$_{\text{0.2}}$ & 76.0$_{\text{0.2}}$
& 76.53 \\
DOP
& \textsc{No}
& 78.3$_{\text{1.6}}$ & 73.0$_{\text{1.2}}$ & 68.5$_{\text{1.6}}$
& 84.5$_{\text{0.8}}$ & 76.2$_{\text{1.2}}$ & 72.2$_{\text{1.8}}$
& 88.3$_{\text{0.7}}$ & 85.5$_{\text{0.8}}$ & 80.7$_{\text{0.9}}$
& 78.58 \\
NUFILT
& \textsc{No}
& 83.6$_{\text{0.2}}$ & 78.0$_{\text{0.2}}$ & 71.0$_{\text{0.9}}$
& 87.3$_{\text{0.1}}$ & 83.1$_{\text{0.3}}$ & 78.1$_{\text{0.9}}$
& 91.6$_{\text{0.1}}$ & \underline{89.2$_{\text{0.1}}$} & 84.7$_{\text{0.8}}$
& 82.96 \\
\midrule
\multicolumn{12}{l}{\textit{Continual Merging-then-Reconstruction methods (data-free)}} \\
C.\ TALL
& \textsc{No}
& 63.7$_{\text{5.0}}$ & 59.8$_{\text{3.0}}$ & 60.7$_{\text{3.2}}$
& 74.2$_{\text{5.3}}$ & 64.9$_{\text{3.6}}$ & 62.5$_{\text{4.3}}$
& 66.3$_{\text{4.6}}$ & 62.7$_{\text{3.5}}$ & 62.4$_{\text{4.0}}$
& 64.13 \\
C.\ EMR
& \textsc{No}
& 72.2$_{\text{1.6}}$ & 59.7$_{\text{1.3}}$ & 53.6$_{\text{1.2}}$
& 81.5$_{\text{1.6}}$ & 67.5$_{\text{1.6}}$ & 60.7$_{\text{1.2}}$
& 82.4$_{\text{2.4}}$ & 69.6$_{\text{3.2}}$ & 56.6$_{\text{1.9}}$
& 67.09 \\
\midrule
\multicolumn{12}{l}{\textit{Continual methods requiring auxiliary data}} \\
C.\ LW-Ada
& \textsc{UL}
& 53.4$_{\text{3.2}}$ & 59.8$_{\text{1.6}}$ & 59.7$_{\text{7.4}}$
& 59.9$_{\text{2.3}}$ & 64.3$_{\text{1.2}}$ & 61.5$_{\text{1.1}}$
& 68.8$_{\text{2.9}}$ & 73.1$_{\text{5.7}}$ & 66.9$_{\text{1.1}}$
& 63.04 \\
C.\ L-WEMoE
& \textsc{UL}
& 68.8$_{\text{7.8}}$ & 63.8$_{\text{3.4}}$ & 49.6$_{\text{15.4}}$
& 72.6$_{\text{3.7}}$ & 67.9$_{\text{2.9}}$ & 55.0$_{\text{7.0}}$
& 75.6$_{\text{7.8}}$ & 74.0$_{\text{5.0}}$ & 56.9$_{\text{19.8}}$
& 64.91 \\
OTMF
& 25\%~\textsc{L}
& 79.7$_{\text{0.3}}$ & 75.5$_{\text{0.2}}$ & 74.4$_{\text{0.3}}$
& --- & --- & ---
& 88.0$_{\text{0.2}}$ & 83.0$_{\text{0.5}}$ & 81.2$_{\text{0.3}}$
& --- \\
MINGLE
& \textsc{UL}
& \underline{85.8$_{\text{0.8}}$} & \underline{81.6$_{\text{1.4}}$} & \underline{77.1$_{\text{2.0}}$}
& \underline{88.3$_{\text{0.6}}$} & \underline{84.9$_{\text{0.8}}$} & \underline{81.9$_{\text{0.9}}$}
& \underline{91.8$_{\text{0.2}}$} & 88.8$_{\text{0.7}}$ & \underline{85.5$_{\text{1.3}}$}
& \underline{85.08} \\
\midrule
\rowcolor{gray!10}
\textbf{\ourmethod\ (Ours)}
& \textbf{\textsc{No}}
& \textbf{88.9$_{\text{0.3}}$} & \textbf{85.2$_{\text{0.2}}$} & \textbf{82.8$_{\text{0.5}}$}
& \textbf{91.3$_{\text{0.2}}$} & \textbf{88.4$_{\text{0.3}}$} & \textbf{86.7$_{\text{0.4}}$}
& \textbf{93.9$_{\text{0.1}}$} & \textbf{92.3$_{\text{0.1}}$} & \textbf{91.6$_{\text{0.2}}$}
& \textbf{89.01} \\
\bottomrule
\end{tabular}
\end{table*}

\begin{table*}[!t]
\caption{Backward transfer (BWT) in percentage points for the continual merging methods in \Cref{tab:main}. Single-model and auxiliary-data results are taken
from~\cite{qiu2026nufilt,qiu2025mingle,yang2025dop,pan2025otmf}. Subscripts denote standard deviations over task orderings. Higher is better. We highlight the \textbf{highest} and \underline{second-highest} mean BWT values in each column. BWT should be interpreted jointly with final accuracy because a conservative merger may obtain high BWT while remaining far from the accuracy frontier.}
\label{tab:bwt}
\centering
\setlength{\tabcolsep}{4pt}
\small
\begin{tabular}{lcrrrrrrrrr|r}
\toprule
& & \multicolumn{3}{c}{\textbf{ViT-B/32}} & \multicolumn{3}{c}{\textbf{ViT-B/16}} & \multicolumn{3}{c}{\textbf{ViT-L/14}} & \\
\cmidrule(lr){3-5}\cmidrule(lr){6-8}\cmidrule(lr){9-11}
\textbf{Method} & \textbf{Data} & $K{=}8$ & $14$ & $20$ & $K{=}8$ & $14$ & $20$ & $K{=}8$ & $14$ & $20$ & \textbf{Avg.} \\
\midrule
\multicolumn{12}{l}{\textit{Continual single-model methods (data-free)}} \\
SWA
& \textsc{No}
& \textminus{}11.5$_{\text{2.2}}$ & \textminus{}8.0$_{\text{1.3}}$ & \textminus{}7.1$_{\text{2.1}}$
& \textminus{}9.7$_{\text{1.5}}$ & \textminus{}7.1$_{\text{1.4}}$ & \textminus{}7.3$_{\text{1.7}}$
& \textminus{}7.3$_{\text{1.4}}$ & \textminus{}5.8$_{\text{1.0}}$ & \textminus{}6.4$_{\text{1.5}}$
& \textminus{}7.80 \\
C.\ TA
& \textsc{No}
& \textminus{}9.6$_{\text{1.5}}$ & \textminus{}1.3$_{\text{1.6}}$ & \textminus{}3.4$_{\text{1.0}}$
& \textminus{}4.2$_{\text{1.0}}$ & \textminus{}1.3$_{\text{0.4}}$ & \textminus{}3.6$_{\text{0.4}}$
& \textminus{}7.1$_{\text{0.8}}$ & \textminus{}1.8$_{\text{0.3}}$ & \textminus{}3.3$_{\text{0.3}}$
& \textminus{}3.96 \\
C.\ TIES
& \textsc{No}
& \textminus{}15.3$_{\text{8.0}}$ & \textbf{1.9$_{\text{0.6}}$} & \textminus{}1.5$_{\text{0.7}}$
& \textminus{}5.5$_{\text{0.4}}$ & \textbf{1.4$_{\text{0.7}}$} & \textbf{\textminus{}1.5$_{\text{1.2}}$}
& \textminus{}13.0$_{\text{5.7}}$ & \textminus{}1.1$_{\text{0.4}}$ & \textminus{}2.9$_{\text{1.0}}$
& \textminus{}4.17 \\
MagMax-Ind
& \textsc{No}
& \textminus{}8.3$_{\text{1.3}}$ & \textminus{}7.4$_{\text{1.4}}$ & \textminus{}7.2$_{\text{1.6}}$
& \textminus{}6.1$_{\text{1.3}}$ & \textminus{}7.4$_{\text{2.0}}$ & \textminus{}8.0$_{\text{2.2}}$
& \textminus{}5.0$_{\text{0.8}}$ & \textminus{}6.0$_{\text{2.1}}$ & \textminus{}6.5$_{\text{2.1}}$
& \textminus{}6.88 \\
KnOTS-TIES
& \textsc{No}
& \textminus{}12.6$_{\text{3.9}}$ & \textbf{1.9$_{\text{0.5}}$} & \underline{\textminus{}1.3$_{\text{0.7}}$}
& \textminus{}13.5$_{\text{5.5}}$ & \underline{1.0$_{\text{0.1}}$} & \textminus{}2.3$_{\text{0.6}}$
& \textminus{}11.6$_{\text{3.6}}$ & \underline{0.3$_{\text{0.3}}$} & \textminus{}2.3$_{\text{0.7}}$
& \textminus{}4.49 \\
TSV-M
& \textsc{No}
& \textminus{}24.0$_{\text{5.6}}$ & \textminus{}26.7$_{\text{4.9}}$ & \textminus{}31.7$_{\text{3.4}}$
& \textminus{}18.5$_{\text{4.6}}$ & \textminus{}22.7$_{\text{3.1}}$ & \textminus{}28.2$_{\text{1.8}}$
& \textminus{}13.0$_{\text{4.0}}$ & \textminus{}15.6$_{\text{3.9}}$ & \textminus{}23.3$_{\text{1.3}}$
& \textminus{}22.63 \\
WUDI-Merging
& \textsc{No}
& \textminus{}17.0$_{\text{7.5}}$ & \textminus{}22.8$_{\text{7.3}}$ & \textminus{}26.0$_{\text{4.1}}$
& \textminus{}12.6$_{\text{5.4}}$ & \textminus{}16.9$_{\text{4.4}}$ & \textminus{}18.5$_{\text{14.2}}$
& \textminus{}7.3$_{\text{3.7}}$ & \textminus{}9.4$_{\text{4.0}}$ & \textminus{}15.8$_{\text{2.9}}$
& \textminus{}16.26 \\
ISO-C
& \textsc{No}
& \textminus{}10.2$_{\text{1.2}}$ & \textminus{}10.4$_{\text{1.9}}$ & \textminus{}10.3$_{\text{1.4}}$
& \textminus{}6.7$_{\text{0.5}}$ & \textminus{}7.1$_{\text{1.1}}$ & \textminus{}9.9$_{\text{1.7}}$
& \textminus{}3.7$_{\text{0.6}}$ & \textminus{}3.7$_{\text{1.7}}$ & \textminus{}5.5$_{\text{1.3}}$
& \textminus{}7.50 \\
OPCM
& \textsc{No}
& \textminus{}6.3$_{\text{1.1}}$ & \textminus{}6.0$_{\text{1.0}}$ & \textminus{}7.8$_{\text{1.5}}$
& \textminus{}4.8$_{\text{0.7}}$ & \textminus{}5.1$_{\text{1.4}}$ & \textminus{}6.3$_{\text{2.2}}$
& \textminus{}2.6$_{\text{1.0}}$ & \textminus{}4.3$_{\text{0.7}}$ & \textminus{}6.5$_{\text{1.8}}$
& \textminus{}5.52 \\
DOP
& \textsc{No}
& \textminus{}6.1$_{\text{2.3}}$ & \textminus{}8.8$_{\text{2.1}}$ & \textminus{}12.5$_{\text{2.8}}$
& \textminus{}3.9$_{\text{1.0}}$ & \textminus{}7.5$_{\text{2.2}}$ & \textminus{}11.4$_{\text{2.8}}$
& \textminus{}3.2$_{\text{1.2}}$ & \textminus{}4.6$_{\text{1.0}}$ & \textminus{}8.4$_{\text{1.4}}$
& \textminus{}7.38 \\
NUFILT
& \textsc{No}
& \textminus{}2.7$_{\text{0.7}}$ & \textminus{}5.7$_{\text{0.9}}$ & \textminus{}8.9$_{\text{2.3}}$
& \textminus{}1.6$_{\text{0.5}}$ & \textminus{}3.5$_{\text{0.6}}$ & \textminus{}7.1$_{\text{1.9}}$
& \textminus{}1.1$_{\text{0.3}}$ & \textminus{}2.0$_{\text{0.3}}$ & \textminus{}4.6$_{\text{0.7}}$
& \textminus{}4.13 \\
\midrule
\multicolumn{12}{l}{\textit{Continual Merging-then-Reconstruction methods (data-free)}} \\
C.\ TALL
& \textsc{No}
& \textminus{}28.9$_{\text{5.6}}$ & \textminus{}30.0$_{\text{3.1}}$ & \textminus{}28.8$_{\text{3.6}}$
& \textminus{}19.7$_{\text{6.0}}$ & \textminus{}27.3$_{\text{3.9}}$ & \textminus{}29.4$_{\text{4.8}}$
& \textminus{}31.2$_{\text{5.3}}$ & \textminus{}32.5$_{\text{3.8}}$ & \textminus{}32.2$_{\text{4.2}}$
& \textminus{}28.89 \\
C.\ EMR
& \textsc{No}
& \textminus{}12.0$_{\text{2.9}}$ & \textminus{}12.2$_{\text{2.3}}$ & \textminus{}15.5$_{\text{2.5}}$
& \textminus{}6.8$_{\text{2.0}}$ & \textminus{}10.7$_{\text{2.4}}$ & \textminus{}15.0$_{\text{3.8}}$
& \textminus{}7.7$_{\text{1.8}}$ & \textminus{}12.7$_{\text{1.3}}$ & \textminus{}20.2$_{\text{2.3}}$
& \textminus{}12.52 \\
\midrule
\multicolumn{12}{l}{\textit{Continual methods requiring auxiliary data}} \\
C.\ LW-Ada
& \textsc{UL}
& \textminus{}32.5$_{\text{3.6}}$ & \textminus{}24.1$_{\text{1.7}}$ & \textminus{}22.7$_{\text{4.3}}$
& \textminus{}27.8$_{\text{2.7}}$ & \textminus{}22.1$_{\text{1.4}}$ & \textminus{}21.4$_{\text{1.2}}$
& \textminus{}24.3$_{\text{3.3}}$ & \textminus{}19.6$_{\text{1.7}}$ & \textminus{}21.7$_{\text{1.1}}$
& \textminus{}24.02 \\
C.\ L-WEMoE
& \textsc{UL}
& \textminus{}20.4$_{\text{9.0}}$ & \textminus{}20.2$_{\text{3.9}}$ & \textminus{}24.5$_{\text{10.0}}$
& \textminus{}18.0$_{\text{6.2}}$ & \textminus{}18.8$_{\text{3.4}}$ & \textminus{}25.8$_{\text{7.9}}$
& \textminus{}17.8$_{\text{5.9}}$ & \textminus{}16.8$_{\text{5.3}}$ & \textminus{}27.9$_{\text{17.2}}$
& \textminus{}21.13 \\
OTMF
& 25\%~\textsc{L}
& \textbf{3.3$_{\text{1.5}}$} & \textminus{}4.9$_{\text{1.2}}$ & \textbf{1.0$_{\text{0.5}}$}
& --- & --- & ---
& \underline{1.9$_{\text{0.8}}$} & \textminus{}1.5$_{\text{1.4}}$ & \underline{\textminus{}1.3$_{\text{2.1}}$}
& --- \\
MINGLE
& \textsc{UL}
& \textminus{}0.6$_{\text{0.4}}$ & \textminus{}1.1$_{\text{0.3}}$ & \textminus{}2.2$_{\text{0.8}}$
& \underline{\textminus{}0.4$_{\text{0.1}}$} & \textminus{}0.9$_{\text{0.1}}$ & \underline{\textminus{}1.9$_{\text{0.4}}$}
& \textminus{}0.6$_{\text{0.1}}$ & \textminus{}1.0$_{\text{0.3}}$ & \textminus{}2.6$_{\text{0.9}}$
& \underline{\textminus{}1.26} \\
\midrule
\rowcolor{gray!10}
\textbf{\ourmethod\ (Ours)}
& \textbf{\textsc{No}}
& \underline{2.8$_{\text{1.3}}$} & \underline{\textminus{}0.9$_{\text{1.0}}$} & \textminus{}3.7$_{\text{1.2}}$
& \textbf{2.4$_{\text{1.1}}$} & \textminus{}0.6$_{\text{0.6}}$ & \textminus{}2.5$_{\text{1.1}}$
& \textbf{4.9$_{\text{4.2}}$} & \textbf{0.8$_{\text{1.4}}$} & \textbf{\textminus{}0.6$_{\text{1.2}}$}
& \textbf{+0.28} \\
\bottomrule
\end{tabular}
\end{table*}

\section{Experiments}\label{sec:experiments}

\subsection{Experimental Setup}\label{sec:exp-setup}

\paragraph{Backbones and task streams.}
We evaluate three CLIP-pretrained vision transformers~\cite{radford2021clip,dosovitskiy2020vit}: ViT-B/32, ViT-B/16, and ViT-L/14.
For each backbone, we construct nested streams with $K\!\in\!\{8,14,20\}$ tasks from the standard model-merging benchmark~\cite{ilharco2023editing,yadav2024ties,qiu2026nufilt}.
The resulting nine cells cover short, medium, and long streams.
Following previous studies~\cite{qiu2026nufilt, qiu2025mingle}, we apply \ourmethod, Continual TALL Mask, and Continual EMR-Merging to the same FusionBench~\cite{tang2025fusionbench} experts for the main comparisons in \Cref{tab:main,tab:bwt}. 
We further conduct controlled experiments using the checkpoints released by ISO-Merging~\cite{marczak2025isomerging} and TSV-Merge~\cite{gargiulo2025tsv}, including ablation studies and the efficiency analysis.
The complete task lists and checkpoint preparation are in the appendix of the extended version.

\paragraph{Streaming protocol.}
At arrival $t$, the task vector $\bm{\Delta}_t=\bm{\Theta}_t-\bm{\Theta}_0$ is merged and then discarded, as in \Cref{sec:method}.
At inference, the task identity selects the task-specific state, as in the reconstruction-based baselines.
To measure sensitivity to arrival order, we evaluate \ourmethod\ over the ten random task orderings used by NUFILT~\cite{qiu2026nufilt} and report the mean and sample standard deviation.
In \Cref{tab:main,tab:bwt}, we report results for each setting to one decimal place and overall averages to two.

\paragraph{Metrics.}
Let $a_t(s)$ denote the test accuracy on task $t$ after $s$ arrivals, where $s\geq t$.
We report
(i) final average accuracy
$\overline{\mathrm{Acc}}=\frac{1}{K}\sum_{t=1}^{K}a_t(K)$;
(ii) cross-ordering deviation $\sigma_{\mathrm{ord}}$, defined as the standard deviation of $\overline{\mathrm{Acc}}$ over the evaluated orderings; and
(iii) backward transfer
\begin{equation}\label{eq:exp-bwt}
\mathrm{BWT}
=
\frac{1}{K-1}
\sideset{}{_{t=1}^{K-1}}\sum
\bigl[a_t(K)-a_t(t)\bigr].
\end{equation}
Positive and negative BWT indicate increases and decreases, respectively, in accuracy relative to task arrival.

\paragraph{Baselines.}
We compare \ourmethod\ with three groups of continual mergers.
The data-free single-model group includes weight averaging (SWA)~\cite{wortsman2022model}, Continual Task Arithmetic~\cite{ilharco2023editing}, Continual TIES-Merging~\cite{yadav2024ties}, MagMax-Ind~\cite{marczak2024magmax}, KnOTS-TIES~\cite{stoica2024knots}, TSV-M~\cite{gargiulo2025tsv}, WUDI-Merging~\cite{cheng2025wudi}, ISO-C~\cite{marczak2025isomerging}, OPCM~\cite{tang2025opcm}, DOP~\cite{yang2025dop}, and NUFILT~\cite{qiu2026nufilt}.
The data-free ``Merging-then-Reconstruction'' group contains one-pass continual extensions of TALL Mask~\cite{wang2023tall} and EMR-Merging~\cite{huang2024emr}; their task-specific components are estimated when each task arrives and are not recomputed after the raw task vector is discarded.
We also report auxiliary-data methods, including Continual LW-AdaMerging~\cite{yang2024adamerging}, Continual LoRA-WEMoE, OTMF~\cite{pan2025otmf}, and MINGLE~\cite{qiu2025mingle}.
These methods additionally require unlabeled or labeled samples, as indicated in \Cref{tab:main,tab:bwt}.

\paragraph{Implementation.}
For the rank allocation in \Cref{eq:rank-schedule}, we set $r_{\min}=8$ and $\eta=0.95$. Adaptive ranks are determined at the second arrival for matrices with $\min(m,n)\geq32$, excluding the text projection.
For the closed-form reconstruction, we set $\beta_0=0.1$ and $\beta_{\max}=1.0$.
The implementation additionally retains a truncated low-rank residual for eligible MLP matrices, with rank $\max(1,\operatorname{round}(\rho r_c))$ bounded by the matrix dimensions, where $\rho=0.25$. The residual is scaled by $\beta_c$.
We use the same hyperparameters across the nine cells. Further details are provided in the appendix of the extended version.

\subsection{Main Results}\label{sec:exp-main}
\Cref{tab:main} reports final average accuracy and cross-ordering deviation over the complete backbone--stream grid.

\paragraph{Overall accuracy.}
\ourmethod\ achieves a nine-cell mean accuracy of $\bm{89.01\%}$, corresponding to $97.0\%$ of the reported mean accuracy of the individual task-specific models.
It outperforms the strongest data-free single-model baseline, NUFILT~\cite{qiu2026nufilt}, by $\bm{6.05}$ percentage points and the auxiliary-data method MINGLE~\cite{qiu2025mingle} by $\bm{3.93}$ points.
\ourmethod\ ranks first in all nine cells. Its margin over the second-best method ranges from $2.07$ points on ViT-L/14 with $K\!=\!8$ to $6.11$ points on ViT-L/14 with $K\!=\!20$.

\paragraph{Long-stream and backbone scaling.}
At fixed $K$, accuracy follows the consistent ordering ViT-B/32 $<$ ViT-B/16 $<$ ViT-L/14.
Longer streams remain more challenging for all methods. 
From $K\!=\!8$ to $K\!=\!20$, the final accuracy of \ourmethod\ decreases by $6.18$, $4.62$, and $2.27$ points on ViT-B/32, ViT-B/16, and ViT-L/14, respectively.
Nevertheless, its advantage over the most directly comparable baseline becomes more pronounced as the stream grows.
The accuracy margin over Continual EMR-Merging increases from $16.68$ to $29.14$ points on ViT-B/32, from $9.83$ to $25.96$ points on ViT-B/16, and from $11.47$ to $35.05$ points on ViT-L/14 between $K\!=\!8$ and $K\!=\!20$.
Thus, although \ourmethod\ does not eliminate the difficulty of long streams, its relative benefit persists and generally increases as more subsequent updates are introduced.
Together with the ablation results, this trend is consistent with state-matrix alignment mitigating the cumulative mismatch affecting earlier task-specific components.

\paragraph{Order robustness.}
For a fixed set of tasks, the final cumulative task-vector matrix $\bm S_K=\sum_{t=1}^{K}\bm\Delta_t$ is independent of the arrival order.
However, \ourmethod\ is not exactly order-invariant because the intermediate principal subspaces and the layer-wise rank allocation depend on the arrival sequence.
Across the ten random orderings, \ourmethod\ achieves $\sigma_{\mathrm{ord}}\leq0.52\%$ in all nine settings, whereas Continual EMR-Merging exhibits deviations between $1.18\%$ and $3.23\%$.
These results show that \ourmethod\ is substantially less sensitive to task order.
The ablation analysis further shows that state-matrix alignment contributes to this robustness.

\paragraph{Backward transfer.}
\Cref{tab:bwt} reports backward transfer under the same protocol.
\ourmethod\ attains the highest nine-cell mean BWT of $\bm{+0.28}$ points, compared with $-1.26$ for MINGLE and $-4.13$ for NUFILT.
It achieves positive BWT in four cells: all three backbones at $K\!=\!8$ and ViT-L/14 at $K\!=\!14$.
At $K\!=\!20$, however, BWT becomes negative on all three backbones.
Thus, \ourmethod\ substantially mitigates but does not completely eliminate task oblivion in long streams.
Even in these settings, it improves BWT over Continual EMR-Merging by $11.76$, $12.44$, and $19.60$ percentage points, respectively.
BWT must be interpreted jointly with final accuracy: for example, Continual TIES-Merging reaches $+1.9$ BWT on ViT-B/32 with $K\!=\!14$ but only $66.2\%$ final accuracy, whereas \ourmethod\ reaches $85.2\%$ with BWT $-0.9$.
Consequently, \ourmethod\ combines the best final accuracy in every cell with the strongest mean retention across the complete evaluation grid.
The much lower BWT of Continual TALL Mask and Continual EMR-Merging supports the central motivation of \Cref{sec:method}: retaining arrival-time task-specific components without updating them as the shared component evolves leads to persistent reconstruction mismatch.

\begin{table}[!t]
\centering
\caption{Final average accuracy (\%) on ViT-B/32 with state alignment off and on, averaged over ten task orderings.}
\label{tab:component-ablation}
\small
\begin{tabular}{lrrrr}
\toprule
&\multicolumn{2}{c}{$K=8$}&\multicolumn{2}{c}{$K=20$}\\
\cmidrule(lr){2-3}\cmidrule(lr){4-5}
Reconstruction & Off & On & Off & On \\
\midrule
Full & 88.46 & \textbf{91.36} & 79.37 & \textbf{83.05} \\
No residual & 84.72 & \textbf{90.16} & 71.49 & \textbf{79.11} \\
No residual/centering & 86.05 & \textbf{87.68} & 73.49 & \textbf{74.89} \\
Direct & 70.74 & \textbf{82.90} & 62.46 & \textbf{74.34} \\
\bottomrule
\end{tabular}
\end{table}

\subsection{Ablation and Diagnostic Analysis}\label{sec:exp-ablation}

\paragraph{State-matrix alignment and reconstruction.}
We study state-matrix alignment under different reconstruction schemes on ViT-B/32 at $K\!\in\!\{8,20\}$.
\emph{Without state-matrix alignment} recomputes $(\bm U_T,\bm V_T)$ after every arrival but skips \Cref{eq:update_w}, leaving each earlier $\bm W_t$ unchanged.
\emph{Direct reconstruction} uses only $\bm U_T\bm W_t\bm V_T^\top$ as the reconstructed task vector, without isotropic calibration, centering, or the MLP residual.
As shown in \Cref{tab:component-ablation}, removing state-matrix alignment reduces the final accuracy of full SST by $2.90$ points at $K\!=\!8$ and $3.68$ points at $K\!=\!20$. Its BWT decreases by $3.31$ and $3.87$ points, and its cross-ordering deviation increases from $0.16\%$ to $0.96\%$ and from $0.43\%$ to $1.20\%$, respectively.
Alignment improves accuracy in all four schemes, including gains of $5.44$ and $7.62$ points without the MLP residual.
Direct reconstruction reduces accuracy by $8.46$ and $8.71$ points, showing the benefit of the remaining reconstruction components.

\paragraph{Reconstruction error.}
For each task $t$ introduced after the first arrival, we measure the normalized reconstruction error $\|\bm\Delta_t-\bm U_s\bm W_t\bm V_s^\top\|_F/\|\bm\Delta_t\|_F$ of the retained task-specific component after $s$ arrivals.
We average the results over ten task orderings on ViT-B/32 with $K=20$.
Original task vectors are used only for offline evaluation; their optimal projections onto the current subspaces serve as the oracle.
As shown in \Cref{tab:recon-error}, \ourmethod\ consistently reduces reconstruction error compared with leaving the state matrices unaligned. After 18 subsequent arrivals, the error is reduced from $1.132$ to $0.916$, close to the oracle error of $0.891$.

\begin{table}[!t]
\centering
\caption{Normalized reconstruction error of the retained task-specific component on ViT-B/32, $K=20$. Lower is better.}
\label{tab:recon-error}
\small
\begin{tabular}{lrrrr}
\toprule
Later arrivals & 1 & 5 & 10 & 18 \\
\midrule
Oracle & 0.843 & 0.867 & 0.880 & 0.891 \\
Unaligned & 1.022 & 1.049 & 1.075 & 1.132 \\
\ourmethod & 0.848 & 0.880 & 0.898 & 0.916 \\
\bottomrule
\end{tabular}
\end{table}

\paragraph{Comparison of alignment methods.}
For ViT-B/32 with $K=20$, without the MLP residual, state-matrix alignment in \ourmethod\ achieves $79.11\%$ accuracy, outperforming orthogonal Procrustes and singular-vector matching ($78.35\%$ and $73.17\%$).
The corresponding reconstruction errors after 18 subsequent arrivals are $0.916$, $1.042$, and $1.189$, respectively, with the same $r\times r$ state storage.

\paragraph{Generalization to language models.}
We evaluate Flan-T5-base on eight GLUE tasks using the same hyperparameters as in the vision experiments. 
\ourmethod\ achieves an average GLUE score of $85.10$, outperforming NUFILT ($83.83$) and OPCM ($80.56$), and approaching that of the individual task-specific models ($86.37$), demonstrating its effectiveness beyond CLIP-based vision models.

\paragraph{Task identity inference.}
We aim for state-of-the-art continual model merging.
Although \ourmethod\ requires the task identity by default, its task selection mechanism is pluggable.
We study two training-free routing strategies on ViT-B/32.
The token-wise strategy selects an MLP correction by projecting its input onto task-specific right singular vectors; the image-wise strategy infers the task identity from shared-model activations.
At $K=8/14/20$, the two strategies achieve $86.98/81.72/75.22\%$ and $88.42/81.34/79.16\%$, respectively, exceeding the reported NUFILT accuracies in all three settings.

\paragraph{Rank sensitivity.}
For ViT-B/32 with $K=20$, we multiply the squared-rank budget by $0.5$, $1$, and $2$.
Over ten task orderings, \ourmethod\ achieves $82.74$, $83.05$, and $83.26\%$ accuracy, with per-task storage of $1.89$, $2.77$, and $4.12$M parameters, respectively, demonstrating robustness to the rank budget.

\paragraph{Long-stream analysis.}
We evaluate \ourmethod\ on a synthetic 100-task stream with ViT-B/32 matrix dimensions.
After 98 subsequent arrivals, \ourmethod\ achieves a normalized reconstruction error of $0.966$ in the random-order experiment, compared with $1.230$ without alignment and $0.941$ for the oracle.
The measured average merge time is $2.48$ seconds per arrival on an RTX 5090 GPU, with approximately $2.74$M additional stored parameters per task.

\paragraph{Efficiency and storage.}
\ourmethod\ stores one compact state matrix per task for each tracked parameter matrix, and low-rank residual factors for eligible MLP matrices, while sharing the cumulative task-vector matrix and the current singular matrices across all tasks.
Its task-specific storage grows linearly, with a smaller per-task increment than retaining a complete task vector.
Merging a 20-task stream takes $52.0$ s on ViT-B/32 and $168.8$ s on ViT-L/14 on an RTX 5090 in our timing experiment (excluding evaluation).
Detailed parameter counts and runtime settings are reported in the appendix of the extended version.

\section{Conclusion}
\label{sec:conclusion}

This work addresses task oblivion in data-free continual ``Merging-then-Reconstruction.'' 
Existing methods retain task-specific components at arrival while later merges update the shared components, making earlier task vectors increasingly difficult to reconstruct.
We propose \ourmethod, which tracks the evolving principal subspaces and synchronously updates all previously retained state matrices to keep the task-specific components compatible with the current shared components.
It then reconstructs each task vector in closed form without task data or test-time optimization. Across three CLIP backbones and stream lengths $K\!\in\!\{8,14,20\}$, \ourmethod\ achieves a mean final accuracy of $\bm{89.01\%}$ and a mean backward transfer of $\bm{+0.28\%}$.
It outperforms NUFILT and MINGLE by $\bm{6.05\%}$ and $\bm{3.93\%}$, respectively. The current formulation assumes a shared initialization and a common parameter architecture, while its task-specific storage grows linearly with the stream length.
Moreover, reconstruction quality remains constrained by the retained low-rank subspaces. Future work may explore compressed state representations and extensions to heterogeneous architectures.

\section*{Acknowledgments}
This work was funded in part by the Fundamental and Interdisciplinary Disciplines Breakthrough Plan of the Ministry of Education of China (No. JYB2025XDXM702) and the Beijing Major Science and Technology Project (No. Z251100008425002).
We also acknowledge the support provided by the fund for building world-class universities (disciplines) at Renmin University of China, as well as by funds from the Beijing Key Laboratory of Research on Large Models and Intelligent Governance and the Engineering Research Center of Next-Generation Intelligent Search and Recommendation, Ministry of Education.

\bibliography{refs}

\clearpage
\appendix
\pagestyle{plain}
\section*{Appendix}
\noindent\textbf{Contents}\\[3pt]
\noindent\textbf{A.\ Supplementary Method Details}\\
\hspace*{1.2em}A.1\ \ Notation and Maintained State \dotfill \pageref{app:notation}\\
\hspace*{1.2em}A.2\ \ Projection Interpretation of State Alignment \dotfill \pageref{app:projection-update}\\
\hspace*{1.2em}A.3\ \ Layer-Adaptive Rank Schedule \dotfill \pageref{app:rank-schedule}\\
\hspace*{1.2em}A.4\ \ MLP Residual Refinement \dotfill \pageref{app:mlp-residual}\\
\hspace*{1.2em}A.5\ \ Closed-Form Reconstruction \dotfill \pageref{app:reconstruction}\\[2pt]
\noindent\textbf{B.\ Theoretical Analysis}\\
\hspace*{1.2em}B.1\ \ Unaligned-State Reconstruction Error \dotfill \pageref{app:unaligned-state}\\
\hspace*{1.2em}B.2\ \ Sequential Alignment Error Bound \dotfill \pageref{app:transport-bound}\\
\hspace*{1.2em}B.3\ \ Order Dependence and Scope \dotfill \pageref{app:order-dependence}\\[2pt]
\noindent\textbf{C.\ Complexity and Storage}\\
\hspace*{1.2em}C.1\ \ Stream-Level Computational Complexity \dotfill \pageref{app:complexity}\\
\hspace*{1.2em}C.2\ \ Parameter and Storage Counts \dotfill \pageref{app:storage-breakdown}\\[2pt]
\noindent\textbf{D.\ Experimental Details}\\
\hspace*{1.2em}D.1\ \ Implementation and Timing \dotfill \pageref{app:repro}\\
\hspace*{1.2em}D.2\ \ Task Lists and Checkpoint Preparation \dotfill \pageref{app:datasets}\\
\hspace*{1.2em}D.3\ \ Exact Task-Ordering Protocol \dotfill \pageref{app:orderings}\\
\hspace*{1.2em}D.4\ \ Baseline Protocol and Settings \dotfill \pageref{app:baselines}\\[2pt]
\noindent\textbf{E.\ Additional Results}\\
\hspace*{1.2em}E.1\ \ Controlled Comparisons \dotfill \pageref{app:comparisons}\\
\hspace*{1.2em}E.2\ \ Component Ablations \dotfill \pageref{app:full-ablation}\\
\hspace*{1.2em}E.3\ \ Alignment and Reconstruction Error \dotfill \pageref{app:extra-diagnostics}\\
\hspace*{1.2em}E.4\ \ Additional Benchmark Results \dotfill \pageref{app:benchmarks}\\
\hspace*{1.2em}E.5\ \ Rank and Hyperparameter Sensitivity \dotfill \pageref{app:sensitivity}\\
\hspace*{1.2em}E.6\ \ Synthetic 100-Task Stream \dotfill \pageref{app:synthetic}\\
\hspace*{1.2em}E.7\ \ Per-Task Accuracy at $K=20$ \dotfill \pageref{app:pertask}\\
\hspace*{1.2em}E.8\ \ Accuracy Across the Stream \dotfill \pageref{app:seqacc}\\[2pt]
\noindent\textbf{F.\ Discussion} \dotfill \pageref{app:discussion}\\
\noindent\textbf{G.\ Limitations} \dotfill \pageref{app:limitations}\\
\noindent\textbf{H.\ Broader Impacts} \dotfill \pageref{app:impacts}

\bigskip\hrule\bigskip

\section{Supplementary Method Details}\label{app:method-details}

\subsection{Notation and Maintained State}\label{app:notation}

For the $c$-th parameter matrix, let $\bm\Delta_t\in\mathbb R^{m\times n}$
denote the corresponding matrix of the task vector arriving at step $t$.
We omit $c$ when considering a single matrix and use $r$ for its
current rank. After $T$ arrivals, \ourmethod\ maintains
\begin{equation}\label{eq:app-state}
\begin{aligned}
\bm S_T&=\sum_{i=1}^{T}\bm\Delta_i,
&\bm W_t^{(T)}&\in\mathbb R^{r\times r}\quad(t\le T),\\
\bm U_T&\in\mathbb R^{m\times r},
&\bm V_T&\in\mathbb R^{n\times r}.
\end{aligned}
\end{equation}
For the thin SVD $\bm S_T=\bm U\bm\Sigma\bm V^\top$,
$\bm U_T=\bm U[:r]$ and $\bm V_T=\bm V[:r]$ consist of the first
$r$ columns of $\bm U$ and $\bm V$, respectively.
We write the state matrix $\bm W_t$ in \Cref{eq:update_w} as
$\bm W_t^{(T)}$ to distinguish its values at different steps.
It represents the task-specific component
\begin{equation}\label{eq:app-represented-component}
\widehat{\bm\Delta}_t^{(T)}
=
\bm U_T\bm W_t^{(T)}\bm V_T^\top.
\end{equation}
We omit the superscript when the step is clear.
\Cref{tab:app-notation} summarizes the notation. For MLP matrices,
\ourmethod\ also retains the residual factors in \Cref{app:mlp-residual}.

\begin{table}[t]
\centering
\caption{Notation for a tracked parameter matrix.}
\label{tab:app-notation}
\small
\renewcommand{\arraystretch}{1.08}
\begin{tabularx}{\columnwidth}{lX}
\toprule
\textbf{Symbol} & \textbf{Meaning} \\
\midrule
$\bm\Delta_t$ & Task-vector matrix arriving for task $t$. \\
$\bm S_T$ & Cumulative task-vector matrix after $T$ arrivals. \\
$\bm U_T,\bm V_T$ & Rank-$r$ principal left and right singular-vector matrices of $\bm S_T$. \\
$\tilde r_c, r_c$ & Candidate and allocated ranks of matrix $c$. \\
$\bm W_t^{(T)}$ & Task-$t$ state matrix expressed in the step-$T$ principal subspaces. \\
$\bm P_T^{U},\bm P_T^{V}$ & Orthogonal projectors $\bm U_T\bm U_T^\top$ and $\bm V_T\bm V_T^\top$. \\
$\widehat{\bm\Delta}_t^{(T)}$ & Retained component $\bm U_T\bm W_t^{(T)}\bm V_T^\top$. \\
$\widetilde{\bm R}_t, r_{\mathrm{res},t}$ & MLP residual retained at arrival and its rank. \\
$\beta_c$ & Reconstruction coefficient shared by all tasks for matrix $c$. \\
\bottomrule
\end{tabularx}
\end{table}

\subsection{Projection Interpretation of State Alignment}\label{app:projection-update}

The entries of $\bm W_t^{(T)}$ are coordinates with respect to
$\bm U_T$ and $\bm V_T$. If we keep these entries unchanged when the
bases change, they generally represent a different matrix.
To express the earlier component in the new bases,
\ourmethod\ computes the two matrices in \Cref{eq:rotation},
\begin{equation}\label{eq:app-cross-subspaces}
\bm L_{T+1}=\bm U_{T+1}^\top\bm U_T,
\qquad
\bm R_{T+1}=\bm V_{T+1}^\top\bm V_T,
\end{equation}
and transforms an earlier state matrix by
\begin{equation}\label{eq:app-state-update}
\bm W_t^{(T+1)}
=
\bm L_{T+1}\bm W_t^{(T)}\bm R_{T+1}^\top.
\end{equation}
Let $\bm P_T^U=\bm U_T\bm U_T^\top$ and
$\bm P_T^V=\bm V_T\bm V_T^\top$. Substitution into
\Cref{eq:app-represented-component} gives
\begin{equation}\label{eq:app-projection-interpretation}
\widehat{\bm\Delta}_t^{(T+1)}
=
\bm P_{T+1}^U
\widehat{\bm\Delta}_t^{(T)}
\bm P_{T+1}^V.
\end{equation}
Thus, alignment projects the previously retained component onto the
updated principal subspaces. In particular, if only the bases change
within the same two subspaces, the represented component is preserved
exactly. Applying \Cref{eq:app-projection-interpretation} successively gives
\begin{equation}\label{eq:app-projector-product}
\widehat{\bm\Delta}_t^{(K)}
=
(\bm P_K^U\cdots\bm P_t^U)
\bm\Delta_t
(\bm P_t^V\cdots\bm P_K^V),
\end{equation}
where the arrival state satisfies
$\widehat{\bm\Delta}_t^{(t)}=\bm P_t^U\bm\Delta_t\bm P_t^V$.
We use this identity in \Cref{app:transport-bound}.

\paragraph{Optimality of each update.}
Among all state matrices in the new bases, \Cref{eq:app-state-update}
gives the closest reconstruction of the previously retained component,
\begin{equation}\label{eq:app-alignment-ls}
\bm W_t^{(T+1)}=\arg\min_{\bm W}
\|\widehat{\bm\Delta}_t^{(T)}-\bm U_{T+1}\bm W\bm V_{T+1}^\top\|_F^2.
\end{equation}
Since the new bases have orthonormal columns, the unique minimizer is
$\bm U_{T+1}^\top\widehat{\bm\Delta}_t^{(T)}\bm V_{T+1}$.
Substituting \Cref{eq:app-represented-component} recovers
\Cref{eq:app-state-update} without revisiting $\bm\Delta_t$.

\paragraph{Comparison with direct projection.}
For the same task $t$, let $\bm C_T=\bm U_T^\top\bm\Delta_t\bm V_T$
be the coefficients obtained by projecting the original task vector
onto the current subspaces. By orthogonality of the projection residual,
\begin{equation}\label{eq:app-error-decomposition}
\begin{aligned}
&\|\bm\Delta_t-\widehat{\bm\Delta}_t^{(T)}\|_F^2\\
&=\|\bm\Delta_t-\bm U_T\bm C_T\bm V_T^\top\|_F^2\\
&\quad+\|\bm C_T-\bm W_t^{(T)}\|_F^2.
\end{aligned}
\end{equation}
The first term is the minimum squared error attainable in the current
subspaces. The second measures the additional error incurred by
retaining and aligning the states sequentially.
In \Cref{app:extra-diagnostics}, we compare the resulting reconstruction
with the direct projection, which serves as the oracle.

\subsection{Layer-Adaptive Rank Schedule}\label{app:rank-schedule}

For matrix $c$, let $r_{\max}=\min(m_c,n_c)$ as in
\Cref{sec:sst}. We set its provisional rank to
$\max(1,\lfloor r_{\max}/8\rfloor)$ at the first arrival.
At the second arrival, we determine the ranks of all tracked matrices
with $r_{\max}\geq32$, excluding the text projection.

Let $\sigma_i^{(c)}$ be the singular values of $\bm S_2^{(c)}$
in descending order. The candidate rank $\tilde r_c$ is the smallest
rank that retains a fraction of at least $\eta$ of the singular-value
sum, subject to the rank limits. Specifically,
\begin{equation}\label{eq:app-layer-energy}
\tilde r_c=\mathrm{clip}_{[r_{\min},r_{\max}]}\!\left(
\min\left\{j:\frac{\sum_{i=1}^{j}\sigma_i^{(c)}}
{\sum_i\sigma_i^{(c)}}\geq\eta\right\}\right).
\end{equation}
We set $\eta=0.95$ and $r_{\min}=8$. We lower-bound the denominator
by $10^{-12}$ and use $r_{\max}$ if no $j$ reaches the threshold.

Each task requires $r_c^2$ entries for its state matrix in layer $c$.
We therefore use the sum of the squared provisional ranks over the
eligible matrices as the shared budget $R_0$. Following \Cref{eq:rank-schedule}, we set
\begin{equation}\label{eq:app-rank-schedule}
r_c=\mathrm{clip}_{[r_{\min},r_{\max}]}
\left(\left\lfloor\tilde r_c\min\left(1,
\sqrt{\frac{R_0}{\sum_j\tilde r_j^2}}\right)\right\rfloor\right).
\end{equation}
If $\sum_j\tilde r_j^2>R_0$, we scale all candidate ranks by the
same factor before rounding down and clipping.
We vary $R_0$ in \Cref{app:sensitivity}.

The first state $\bm W_1^{(1)}$ is formed at the provisional rank.
At the second arrival, $\bm L_2$ and $\bm R_2$ each have $r_c$ rows
and $\max(1,\lfloor r_{\max}/8\rfloor)$ columns. Consequently,
$\bm L_2\bm W_1^{(1)}\bm R_2^\top$ has size $r_c\times r_c$.
The adaptive ranks remain fixed thereafter.

For other tracked matrices, the rank at step $T$ is
$\max(1,\lfloor r_{\max}/\max(8,T)\rfloor)$.
We maintain running means for the remaining parameters, including
one-dimensional parameters and the CLIP text projection.

\subsection{MLP Residual Refinement}\label{app:mlp-residual}

For each eligible MLP matrix, \ourmethod\ retains part of the update
that lies outside the rank-$r$ approximation at arrival.
Using \Cref{eq:app-represented-component} at $T=t$, we compute
\begin{equation}\label{eq:app-mlp-residual}
\bm E_t=\bm\Delta_t-\widehat{\bm\Delta}_t^{(t)}
\end{equation}
and store the factors of its truncated SVD,
\begin{equation}\label{eq:app-residual-svd}
\widetilde{\bm R}_t
=\widetilde{\bm U}_t\widetilde{\bm\Sigma}_t\widetilde{\bm V}_t^\top.
\end{equation}
For an MLP matrix with $\min(m,n)\geq32$, the residual rank is
\begin{equation}\label{eq:app-residual-cap}
r_{\mathrm{res},t}=\min\{m,n,\max(1,\operatorname{round}(\rho r))\},
\end{equation}
where $\rho=0.25$ and $r$ is the rank used when task $t$ arrives.
In particular, the first residual is computed at the provisional rank.
The factors of $\widetilde{\bm R}_t$ represent an update in the
original parameter coordinates. They therefore remain fixed when
$\bm U_T$ and $\bm V_T$ change. We evaluate their contribution in
\Cref{app:full-ablation}.

\subsection{Closed-Form Reconstruction}\label{app:reconstruction}

Let $\bm S_T=\bm U\bm\Sigma\bm V^\top$ be the thin singular value decomposition
of the cumulative matrix. As in the main paper, the isotropically calibrated
cumulative component is
\begin{equation}\label{eq:app-isotropic-component}
\widehat{\bm S}_T=
\frac{\mathrm{tr}(\bm\Sigma)}{\min\{m,n\}}\bm U\bm V^\top.
\end{equation}
We center the retained component in \Cref{eq:app-represented-component}
by the mean task vector,
\begin{equation}\label{eq:app-centered-component}
\bm D_t^{(T)}=\widehat{\bm\Delta}_t^{(T)}-\frac{1}{T}\bm S_T.
\end{equation}
For a given coefficient $\beta$, the reconstruction in the main text is
\begin{equation}\label{eq:app-core-reconstruction}
\bm\Delta_t(\beta)=\widehat{\bm S}_T+\beta\bm D_t^{(T)}.
\end{equation}
We fit one coefficient for each parameter matrix $c$ using all $T$
tasks. The unconstrained least-squares problem is
\begin{equation}\label{eq:app-beta-objective}
\widetilde\beta_c=\arg\min_{\beta\in\mathbb R}
\sum_{t=1}^{T}\|\bm\Delta_t(\beta)-\widehat{\bm\Delta}_t^{(T)}\|_F^2.
\end{equation}
For a positive denominator, differentiation gives
\begin{equation}\label{eq:app-beta-solution}
\widetilde\beta_c=
\frac{\sum_{t=1}^{T}\langle\bm D_t^{(T)},
\widehat{\bm\Delta}_t^{(T)}-\widehat{\bm S}_T\rangle_F}
{\sum_{t=1}^{T}\|\bm D_t^{(T)}\|_F^2}.
\end{equation}
The interval-constrained solution is
\begin{equation}\label{eq:app-beta-clipped}
\beta_c=\mathrm{clip}_{[\beta_0,\beta_{\max}]}(\widetilde\beta_c),
\quad \beta_0=0.1,\ \beta_{\max}=1.
\end{equation}
For $\min(m,n)<32$ or $\sum_{t=1}^T\|\bm D_t^{(T)}\|_F^2<10^{-12}$,
we use $\beta_c=0.4$.
We then apply the same coefficient to the MLP residual. The resulting
parameter matrix for task $t$ is
\begin{equation}\label{eq:app-final-reconstruction}
\bm\Theta_0+\bm\Delta_t(\beta_c)+\beta_c\widetilde{\bm R}_t,
\end{equation}
where $\bm\Theta_0$ denotes the corresponding pretrained matrix and
$\widetilde{\bm R}_t=\bm 0$ for matrices without residual factors.
The thin SVD factors and $\beta_c$ are shared across all queries at step $T$.

\section{Theoretical Analysis}\label{app:theory}

We first characterize the reconstruction error of an unchanged state
matrix when the principal subspaces evolve. We then bound the error of
sequential alignment relative to direct projection onto the final subspaces.

\subsection{Unaligned-State Reconstruction Error}\label{app:unaligned-state}

\begin{proposition}[Unaligned state under changed subspaces]
\label{prop:app-unaligned}
For steps $t$ and $T$ with the same retained rank $r$, let
\begin{equation*}
\bm C_t=\bm U_t^\top\bm\Delta_t\bm V_t,
\qquad
\bm C_T=\bm U_T^\top\bm\Delta_t\bm V_T.
\end{equation*}
If $\langle\bm C_t,\bm C_T\rangle_F\leq\|\bm C_t\|_F^2$, then
\begin{equation}\label{eq:app-unaligned-bound}
\left\|
\bm\Delta_t-\bm U_T\bm C_t\bm V_T^\top
\right\|_F^2
\geq
\left\|
\bm\Delta_t-\bm U_t\bm C_t\bm V_t^\top
\right\|_F^2.
\end{equation}
\end{proposition}

\begin{proof}
Because $\bm U_t$ and $\bm V_t$ have orthonormal columns,
$\bm U_t\bm C_t\bm V_t^\top$ is the two-sided orthogonal projection
of $\bm\Delta_t$ onto the arrival-time principal subspaces. Therefore,
\begin{equation}\label{eq:app-arrival-error}
\left\|
\bm\Delta_t-\bm U_t\bm C_t\bm V_t^\top
\right\|_F^2
=
\|\bm\Delta_t\|_F^2-\|\bm C_t\|_F^2.
\end{equation}
For the unaligned reconstruction in the current subspaces,
\begin{align}
&\left\|
\bm\Delta_t-\bm U_T\bm C_t\bm V_T^\top
\right\|_F^2 \nonumber\\
&=\|\bm\Delta_t\|_F^2+\|\bm C_t\|_F^2
-2\left\langle
\bm\Delta_t,\bm U_T\bm C_t\bm V_T^\top
\right\rangle_F \nonumber\\
&=\|\bm\Delta_t\|_F^2+\|\bm C_t\|_F^2
-2\langle\bm C_T,\bm C_t\rangle_F.\label{eq:app-current-error}
\end{align}
The assumed inequality makes the last expression at least
$\|\bm\Delta_t\|_F^2-\|\bm C_t\|_F^2$, which equals
\Cref{eq:app-arrival-error}. This proves \Cref{eq:app-unaligned-bound}.
\end{proof}

Subtracting \Cref{eq:app-arrival-error} from \Cref{eq:app-current-error}
gives $2\langle\bm C_t,\bm C_t-\bm C_T\rangle_F$.
Thus, the error increases strictly if
$\langle\bm C_t,\bm C_T\rangle_F<\|\bm C_t\|_F^2$
and remains unchanged in the equality case.

\subsection{Sequential Alignment Error Bound}\label{app:transport-bound}

We use the standard singular-subspace perturbation result of
Wedin~\cite{wedin1972perturbation}. For a fixed rank $r<\min(m,n)$,
consider $\bm S_s$ and $\bm S_{s+1}=\bm S_s+\bm\Delta_{s+1}$.
We assume a positive spectral gap
\begin{equation}\label{eq:app-spectral-gap}
\begin{aligned}
\delta_s=\min\bigl\{&
\sigma_r(\bm S_s)-\sigma_{r+1}(\bm S_{s+1}),\\
&\sigma_r(\bm S_{s+1})-\sigma_{r+1}(\bm S_s)
\bigr\}>0.
\end{aligned}
\end{equation}
Under this condition, the differences between consecutive left and right
principal-subspace projectors satisfy
\begin{equation}\label{eq:app-wedin-projectors}
\max\left\{
\|\bm P_{s+1}^U-\bm P_s^U\|_2,
\|\bm P_{s+1}^V-\bm P_s^V\|_2
\right\}
\leq
\frac{\|\bm\Delta_{s+1}\|_2}{\delta_s}.
\end{equation}

For completeness, let $\bm U_{s+1,\perp}$ and $\bm V_{s+1,\perp}$ be
orthonormal complements of the new retained bases. Write $M$ for the maximum
of $\|\bm U_{s+1,\perp}^\top\bm U_s\|_2$ and
$\|\bm V_{s+1,\perp}^\top\bm V_s\|_2$. Projecting the singular-vector
relations for $\bm S_s$ onto these complements and using
$\bm S_{s+1}=\bm S_s+\bm\Delta_{s+1}$ gives
\[
\sigma_r(\bm S_s)M\leq\sigma_{r+1}(\bm S_{s+1})M
+\|\bm\Delta_{s+1}\|_2.
\]
For equal-dimensional subspaces the two projector differences have norms
corresponding to these two complement overlaps. Since
$\delta_s\leq\sigma_r(\bm S_s)-\sigma_{r+1}(\bm S_{s+1})$, the stated bound
follows.

\begin{theorem}[Sequential state-alignment error]
\label{thm:app-transport}
For task $t\leq K$, suppose the retained rank is fixed from step $t$ through step $K$ and \Cref{eq:app-spectral-gap} holds for every
$s=t,\ldots,K-1$. Then
\begin{equation}\label{eq:app-transport-bound}
\begin{aligned}
&\left\|
\widehat{\bm\Delta}_t^{(K)}
-
\bm P_K^U\bm\Delta_t\bm P_K^V
\right\|_F \\
&\quad\leq
2\|\bm\Delta_t\|_F
\sum_{s=t}^{K-1}
\frac{\|\bm\Delta_{s+1}\|_2}{\delta_s}.
\end{aligned}
\end{equation}
\end{theorem}
\begin{proof}
Let
$\bm A=\bm P_K^U\cdots\bm P_t^U$ and
$\bm B=\bm P_t^V\cdots\bm P_K^V$. By
\Cref{eq:app-projector-product}, $\widehat{\bm\Delta}_t^{(K)}=\bm A\bm\Delta_t\bm B$.
Since every orthogonal projector has operator norm at most one,
\begin{align*}
&\|\bm A\bm\Delta_t\bm B
-\bm P_K^U\bm\Delta_t\bm P_K^V\|_F\\
&\quad\leq
\|\bm A-\bm P_K^U\|_2\|\bm\Delta_t\|_F
+
\|\bm B-\bm P_K^V\|_2\|\bm\Delta_t\|_F.
\end{align*}
By idempotence of the projectors,
\[
\bm A-\bm P_K^U
=\sum_{s=t}^{K-1}
\bm P_K^U\cdots\bm P_{s+1}^U(\bm P_s^U-\bm P_{s+1}^U).
\]
Applying the same identity to $\bm B^\top$ and taking norms gives
\begin{align*}
\|\bm A-\bm P_K^U\|_2
&\leq\sum_{s=t}^{K-1}
\|\bm P_{s+1}^U-\bm P_s^U\|_2,\\
\|\bm B-\bm P_K^V\|_2
&\leq\sum_{s=t}^{K-1}
\|\bm P_{s+1}^V-\bm P_s^V\|_2.
\end{align*}
Applying \Cref{eq:app-wedin-projectors} to both sums proves
\Cref{eq:app-transport-bound}.
\end{proof}

By \Cref{eq:app-error-decomposition}, the left-hand side of
\Cref{eq:app-transport-bound} is precisely the norm of the difference
between the sequentially aligned and directly projected coefficients.
The bound is small when the cumulative perturbation relative to the
spectral gaps is small. Under \Cref{eq:app-rank-schedule}, the rank of
each eligible matrix is fixed from the second arrival onward.
The fixed-rank condition therefore holds for the tasks $t\geq2$
evaluated in \Cref{app:extra-diagnostics}.

\subsection{Order Dependence and Scope}\label{app:order-dependence}

For a fixed set of task vectors, $\bm S_K=\sum_{t=1}^K\bm\Delta_t$
is independent of their arrival order. With a fixed choice of singular
vectors, the same holds for $\widehat{\bm S}_K$ in
\Cref{eq:app-isotropic-component}.
However, the first two arrivals determine the adaptive ranks, and the
intermediate subspaces determine the product of projectors in
\Cref{eq:app-projector-product}. Each MLP residual also depends on
the subspaces at its arrival. These differences can affect the
reconstructed task vectors even when the final sum is unchanged.
Nevertheless, the standard deviation of final accuracy over ten
orderings is at most $0.52$ percentage points in all nine settings
of \Cref{tab:main}.

\section{Complexity and Storage}\label{app:algo-complexity}

\subsection{Stream-Level Computational Complexity}\label{app:complexity}

For an $m\times n$ matrix with fixed rank $r$, the cumulative update costs
$\mathcal O(mn)$. Computing the dense thin SVD and retaining the leading
singular vectors costs $\mathcal O(mn\min(m,n))$. Constructing the projection
matrices and creating the new state matrix cost $\mathcal O((m+n)r^2)$ and
$\mathcal O(mnr)$, respectively, while aligning $T$ earlier states costs
$\mathcal O(Tr^3)$. Since $r\leq\min(m,n)$, the per-arrival core complexity is
\begin{equation}\label{eq:app-core-complexity}
\mathcal O(mn\min(m,n)+Tr^3).
\end{equation}
The one-time rank allocation and, for eligible MLP matrices, the dense SVD
used to extract the residual have the same matrix-decomposition order of
complexity. For a stream of $K$ arrivals the total cost is
\begin{equation}\label{eq:app-stream-complexity}
\mathcal O(Kmn\min(m,n)+K^2r^3),
\end{equation}
where the first two arrivals contribute a constant number of matrix
decompositions and state updates. The quadratic term follows from
aligning $\sum_{T=1}^{K-1}T=K(K-1)/2$ historical states over the stream.

At the first query after an arrival, the implementation computes the thin
SVD for isotropic calibration and reconstructs the $T$ retained task
components to obtain the shared coefficient. This costs
$\mathcal O(mn\min(m,n)+Tmnr)$ per tracked matrix. The SVD factors and the
coefficient are cached for subsequent queries at the same step. The calibrated
matrix is formed again from the cached factors in
$\mathcal O(mn\min(m,n))$ operations in the current implementation. The
low-rank task component and the MLP residual require $\mathcal O(mnr)$ and
$\mathcal O(mnr_{\mathrm{res},t})$ operations, respectively. These operations
use the maintained parameter statistics without test-time optimization.

\subsection{Parameter and Storage Counts}\label{app:storage-breakdown}

For one $m\times n$ tracked matrix after $K$ arrivals, with current retained rank $r$, the persistent state contains
one cumulative matrix, the current left and right subspaces, $K$ state
matrices, and optional residual factors. The exact number of stored scalar
values is
\begin{equation}\label{eq:app-storage-count}
\begin{aligned}
N_{m,n}(K)={}&mn+(m+n)r+Kr^2\\
&+(m+n+1)\sum_{t=1}^{K}r_{\mathrm{res},t},
\end{aligned}
\end{equation}
where $r_{\mathrm{res},t}=0$ for matrices without an MLP residual.
Since $(m+n)r\leq 2mn$, the first three terms give the core storage
cost $\mathcal O(mn+Kr^2)$. The ratio to one full task-vector matrix is
\begin{equation}\label{eq:app-storage-ratio}
\frac{N_{m,n}(K)}{mn}
=1+\frac{(m+n)r+Kr^2}{mn}
+\frac{m+n+1}{mn}\sum_{t=1}^{K}r_{\mathrm{res},t}.
\end{equation}
We sum \Cref{eq:app-storage-count} over the tracked matrices and add the
running means of the remaining parameters. The count covers the shared and task-specific states,
excluding the pretrained model and the temporary query cache.

\Cref{tab:app-storage-breakdown} gives the counts for ViT-B/32 after
$20$ arrivals with seed $42$. We track $52$ matrices, including $24$ MLP
matrices. The first task uses residual rank $24$ in each MLP matrix.
From the second task onward, the residual ranks range from $22$ to $26$,
with a mean of $25.25$.

\begin{table}[t]
\centering
\caption{Number of stored scalars on ViT-B/32 at $K=20$.
Ratios are relative to one task-specific checkpoint ($113.45$M parameters).}
\label{tab:app-storage-breakdown}
\small
\renewcommand{\arraystretch}{1.10}
\begin{tabularx}{\columnwidth}{l*{2}{>{\raggedleft\arraybackslash}X}}
\toprule
\textbf{Component} & \textbf{Millions} & \textbf{Ratio} \\
\midrule
Cumulative matrix $\bm S_K$ & $110.70$ & $0.976\times$ \\
Principal subspaces $\bm U_K,\bm V_K$ & $18.58$ & $0.164\times$ \\
State matrices $\{\bm W_t\}_{t=1}^{K}$ & $8.91$ & $0.079\times$ \\
MLP residual factors & $46.44$ & $0.409\times$ \\
Other running means & $2.75$ & $0.024\times$ \\
\midrule
\rowcolor{gray!10}
\textbf{Total} & $\bm{187.38}$ & $\bm{1.652\times}$ \\
\bottomrule
\end{tabularx}
\end{table}

The shared state occupies $132.03$M values. The state matrices and MLP
residuals together occupy $55.35$M values for $20$ tasks, averaging
$2.77$M per task, or about $2.4\%$ of a complete checkpoint.

\section{Experimental Details}\label{app:reproducibility}

\subsection{Implementation and Timing}\label{app:repro}

\Cref{tab:hyperparams} lists the hyperparameters of \ourmethod\ for
all nine settings. For each tracked matrix, we compute a dense thin
SVD and retain the leading singular vectors.
For \ourmethod, Continual TALL Mask, and Continual EMR-Merging, we
compute final average accuracy and BWT separately for each of the ten
task orderings in \Cref{tab:orderings}. We report their means and sample
standard deviations. Each setting has equal weight in the overall
average.

\paragraph{Backward transfer.}
For each task $t<K$, \Cref{eq:exp-bwt} compares its final accuracy
$a_t(K)$ with its accuracy $a_t(t)$ at arrival.
For \ourmethod, we reuse the final accuracies from \Cref{tab:main}
and replay each stream in the same order to obtain the $K-1$ arrival
accuracies. As a consistency check, we also evaluate the last task
and obtain the same accuracy in both runs for all $90$ streams.
For Continual TALL Mask and Continual EMR-Merging, we measure the
arrival and final accuracies in the same run.
\begin{table*}[t]
\centering
\caption{Hyperparameters of \ourmethod\ for the nine settings in \Cref{tab:main,tab:bwt}.}
\label{tab:hyperparams}
\small
\begin{tabular}{lll}
\toprule
Symbol & Value & Role \\
\midrule
Initial rank & $\max(1,\lfloor\min(m_c,n_c)/8\rfloor)$ & rank at the first arrival \\
$r_{\min}$ & 8 & adaptive rank lower bound \\
$\eta$ & 0.95 & cumulative singular-value threshold \\
$R_0$ & sum of squared initial ranks & squared-rank budget \\
$\beta_0,\beta_{\max}$ & $0.1,1.0$ & coefficient bounds \\
Fallback & 0.4 & fallback value of $\beta_c$ \\
$\rho$ & 0.25 & residual-rank fraction (MLP only) \\
Residual scale & $\beta_c$ & MLP residual coefficient \\
\bottomrule
\end{tabular}
\end{table*}
\paragraph{Runtime.}
We time the 20-task stream with seed $42$ on a single NVIDIA RTX 5090,
synchronizing the GPU before and after each operation. The merge time
in \Cref{tab:app-runtime} sums the $20$ updates and excludes checkpoint
loading, task-vector construction, and evaluation.
After the last arrival, the first reconstruction computes the SVD
factors and layer-wise coefficients. The next three reconstructions
reuse these quantities.

\begin{table}[t]
\centering
\caption{Merge and reconstruction costs for a 20-task stream.}
\label{tab:app-runtime}
\small
\begin{tabular*}{\columnwidth}{@{\extracolsep{\fill}}lrr@{}}
\toprule
Operation & ViT-B/32 & ViT-L/14 \\
\midrule
Merge, full stream & 52.0 s & 168.8 s \\
Merge, per arrival & 2.60 s & 8.44 s \\
First reconstruction & 1.71 s & 5.44 s \\
Cached reconstruction & 13 ms & 37 ms \\
Peak GPU memory & 2.5 GiB & 7.3 GiB \\
\bottomrule
\end{tabular*}
\end{table}

\subsection{Task Lists and Checkpoint Preparation}\label{app:datasets}

The three streams are nested. \Cref{tab:base-ids} gives the complete task
list and the canonical identifiers used by the ordering generator. The
first eight tasks follow the standard Task Arithmetic model-merging
benchmark~\cite{ilharco2023editing}. The 14-task and 20-task extensions
follow the released continual-merging benchmark configuration of
NUFILT~\cite{qiu2026nufilt}.

\paragraph{Checkpoint preparation.}
For each backbone, we subtract the common pretrained parameters
$\bm\Theta_0$ from each expert $\bm\Theta_t$ to obtain $\bm\Delta_t$.
For the three continual Merging-then-Reconstruction methods in
\Cref{tab:main,tab:bwt}, we use the OpenAI CLIP initialization and
the task-specific vision encoders released by \texttt{tanganke} for
FusionBench~\cite{tang2025fusionbench}.
We concatenate the query, key, and value projections in that order
to form the fused attention matrices in \texttt{open\_clip}. We keep
the pretrained visual projection and text parameters. After reconstruction,
we split the fused projections and evaluate the vision encoder using
the CLIP image processor, zero-shot classifiers, and TALL20 evaluation
splits provided by FusionBench.

For the controlled comparisons, ablations, and timing experiments, we
use the checkpoints released by ISO-Merging~\cite{marczak2025isomerging}
and TSV-Merge~\cite{gargiulo2025tsv} in their native \texttt{open\_clip}
format. The methods in each controlled comparison share the same
initialization, experts, evaluation transform, and task order.
The EMNIST task uses Letters in FusionBench and Digits in the
controlled comparisons.

\begin{table}[t]
\centering
\caption{Canonical task identifiers. The $K=8$, $14$, and $20$ streams use
the first $8$, $14$, and $20$ entries, respectively.}
\label{tab:base-ids}
\small
\begin{tabular}{rl rl}
\toprule
\textbf{ID} & \textbf{Dataset} & \textbf{ID} & \textbf{Dataset} \\
\midrule
0 & SUN397 & 10 & FER2013 \\
1 & Stanford Cars & 11 & Oxford-IIIT Pet \\
2 & RESISC45 & 12 & STL-10 \\
3 & EuroSAT & 13 & CIFAR-100 \\
4 & SVHN & 14 & CIFAR-10 \\
5 & GTSRB & 15 & Food-101 \\
6 & MNIST & 16 & Fashion-MNIST \\
7 & DTD & 17 & EMNIST \\
8 & Flowers102 & 18 & KMNIST \\
9 & PCAM & 19 & Rendered SST-2 \\
\bottomrule
\end{tabular}
\end{table}

\paragraph{Evaluation.}
We use the \texttt{open\_clip} evaluation transform for the controlled
comparisons. In FusionBench, we evaluate batches of $128$ images
without shuffling and use the validation split for Food-101.

\subsection{Exact Task-Ordering Protocol}\label{app:orderings}

For each $K\in\{8,14,20\}$ and seed $s\in\{42,\ldots,51\}$, we
shuffle a fresh copy of the first $K$ task IDs in \Cref{tab:base-ids}
using Python's \texttt{random.Random(s).shuffle}.
The task sets are nested, but the order is generated separately for
each stream length. We use each of the $30$ permutations in
\Cref{tab:orderings} for all three backbones.

\begin{table*}[t]
\centering
\caption{Generated task orderings as dataset-ID sequences (\Cref{tab:base-ids}). The ordering for each $(K,\text{seed})$ is shared across backbones.}
\label{tab:orderings}
\small
\renewcommand\arraystretch{1.05}
\begin{tabular}{cl}
\toprule
\textbf{Seed} & \textbf{Arrival order (dataset IDs)} \\
\midrule
\multicolumn{2}{l}{\textit{$K=8$}} \\
42 & \texttt{3,4,6,7,2,5,0,1} \\
43 & \texttt{6,7,4,3,1,5,2,0} \\
44 & \texttt{2,5,3,1,0,7,4,6} \\
45 & \texttt{5,7,1,0,2,6,3,4} \\
46 & \texttt{6,5,2,7,4,0,3,1} \\
47 & \texttt{6,1,2,7,4,3,0,5} \\
48 & \texttt{6,0,3,2,7,4,1,5} \\
49 & \texttt{7,4,5,6,0,3,2,1} \\
50 & \texttt{0,3,4,1,5,2,6,7} \\
51 & \texttt{7,2,0,1,5,4,6,3} \\
\midrule
\multicolumn{2}{l}{\textit{$K=14$}} \\
42 & \texttt{8,12,7,6,13,11,5,2,9,3,4,0,1,10} \\
43 & \texttt{8,9,10,13,6,12,3,1,5,7,2,11,4,0} \\
44 & \texttt{4,7,11,5,10,0,9,3,13,2,1,12,8,6} \\
45 & \texttt{2,9,8,11,3,12,0,5,10,1,13,7,6,4} \\
46 & \texttt{7,13,8,5,11,12,4,2,3,10,9,0,6,1} \\
47 & \texttt{2,11,12,0,10,3,9,4,13,7,8,6,1,5} \\
48 & \texttt{6,0,11,9,1,7,12,3,4,10,13,2,5,8} \\
49 & \texttt{4,11,3,10,2,7,9,0,8,12,13,6,5,1} \\
50 & \texttt{9,6,8,1,2,12,0,11,13,3,10,5,4,7} \\
51 & \texttt{0,1,10,5,7,11,6,4,9,13,2,12,8,3} \\
\midrule
\multicolumn{2}{l}{\textit{$K=20$}} \\
42 & \texttt{19,5,14,4,9,13,15,18,6,12,17,10,1,11,2,16,7,8,0,3} \\
43 & \texttt{8,13,5,2,6,3,17,0,16,18,7,19,12,15,10,11,14,4,9,1} \\
44 & \texttt{8,14,15,10,2,12,7,9,11,1,19,0,4,18,6,5,3,17,16,13} \\
45 & \texttt{16,3,10,18,17,9,6,14,11,12,7,1,0,5,4,2,19,15,13,8} \\
46 & \texttt{13,15,3,19,14,16,6,10,5,17,11,0,18,8,9,4,7,1,12,2} \\
47 & \texttt{1,5,16,3,18,17,7,15,19,0,9,12,6,8,4,10,14,13,2,11} \\
48 & \texttt{18,0,8,13,5,19,16,3,7,1,14,2,15,12,11,6,9,4,10,17} \\
49 & \texttt{14,6,7,1,9,5,16,19,4,18,15,0,17,8,12,10,3,13,11,2} \\
50 & \texttt{9,4,6,10,0,2,16,14,17,3,13,18,1,5,12,19,7,11,8,15} \\
51 & \texttt{0,10,1,14,2,9,11,18,15,12,6,4,8,3,13,19,5,17,16,7} \\
\bottomrule
\end{tabular}
\end{table*}

\subsection{Baseline Protocol and Settings}\label{app:baselines}

\Cref{tab:baseline-hparams} summarizes the settings of the three
continual Merging-then-Reconstruction methods. We use the same
settings in \Cref{tab:main,tab:bwt,tab:app-controlled}.
The single-model and auxiliary-data results in \Cref{tab:main,tab:bwt}
are taken from~\cite{qiu2026nufilt,qiu2025mingle,yang2025dop,pan2025otmf}.
We also evaluate OPCM and NUFILT on the same ViT-B/32 experts as
\ourmethod\ in \Cref{app:benchmarks}.
\begin{table}[t]
\centering
\caption{Settings of the three continual Merging-then-Reconstruction methods.}
\label{tab:baseline-hparams}
\small
\begin{tabularx}{\columnwidth}{lX}
\toprule
Method & Setting \\
\midrule
\ourmethod & \Cref{tab:hyperparams} \\
C.\ TALL & Mask threshold $0.4$, reconstruction scale $1.0$ \\
C.\ EMR & Running sign election and maximum magnitude, with a fixed mask and scale per task \\
\bottomrule
\end{tabularx}
\end{table}

\paragraph{Single-model and auxiliary-data methods.}
Among the data-free single-model methods, SWA~\cite{wortsman2022model}
averages the models seen so far, whereas Continual Task
Arithmetic~\cite{ilharco2023editing} adds scaled task vectors.
Continual TIES-Merging~\cite{yadav2024ties} trims each task vector,
elects a sign for each coordinate, and combines the entries that agree
with it. OPCM~\cite{tang2025opcm} projects new updates onto the
orthogonal complement of earlier directions and rescales the result.
DOP~\cite{yang2025dop} combines directions for stability and plasticity.
NUFILT~\cite{qiu2026nufilt} employs a null-space filter and a
projection-aware adapter.

Among the methods using auxiliary data, Continual
LW-AdaMerging~\cite{yang2024adamerging} learns layer-wise coefficients
from unlabeled samples, and Continual LoRA-WEMoE tunes a compressed
expert router. OTMF~\cite{pan2025otmf} uses labeled samples to fit
transport masks. MINGLE~\cite{qiu2025mingle} adapts gated low-rank
experts by distillation.

\paragraph{Continual TALL Mask.}
At arrival $t$, we compute an element-wise Boolean mask
\begin{equation}
\bm m_t=\mathbf{1}\!\left\{
|\bm\Delta_t|>\lambda|\bm S_t-\bm\Delta_t|
\right\},\qquad \lambda=0.4,
\end{equation}
where $\bm S_t=\sum_{i=1}^{t}\bm\Delta_i$.
After $K$ arrivals we reconstruct task $t$ with
$\bm m_t\odot\bm S_K$.

\paragraph{Continual EMR-Merging.}
At each arrival, the running mean determines the sign of each
coordinate. We mask out entries of the incoming task vector that
disagree with this sign. The shared vector takes the elected sign
and the larger of the previous magnitude and the incoming masked
magnitude at each coordinate.
We obtain the task-specific scale by summing the layer-wise mean
absolute values before masking and dividing by the corresponding
sum after masking. We lower-bound the denominator by $10^{-8}$.
We store both the mask and the scale at arrival and apply them to
the final shared vector at inference.

\section{Additional Results}\label{app:additional}

\subsection{Controlled Comparisons}\label{app:comparisons}

We further compare the three continual Merging-then-Reconstruction
methods on the second set of experts described in \Cref{app:datasets}.
As shown in \Cref{tab:app-controlled}, \ourmethod\ achieves the highest
final accuracy and BWT in all nine settings.
Its accuracy advantage over Continual EMR-Merging again grows with
stream length on all three backbones. From $K=8$ to $K=20$, the
margin increases from $10.32$ to $12.83$ points on ViT-B/32, from
$7.50$ to $8.70$ points on ViT-B/16, and from $3.62$ to $9.09$
points on ViT-L/14.

\begin{table*}[!t]
\centering
\caption{Controlled comparisons of the three continual Merging-then-Reconstruction methods. Subscripts denote sample standard deviations over ten task orderings. Bold indicates the best result for each metric in each setting.}
\label{tab:app-controlled}
\small
\setlength{\tabcolsep}{3pt}
\begin{tabular*}{\linewidth}{@{\extracolsep{\fill}}llrrrrrr@{}}
\toprule
& & \multicolumn{3}{c}{Final average accuracy (\%)} & \multicolumn{3}{c}{BWT (percentage points)} \\
\cmidrule(lr){3-5}\cmidrule(lr){6-8}
Backbone & $K$ & C.\ TALL & C.\ EMR & \ourmethod & C.\ TALL & C.\ EMR & \ourmethod \\
\midrule
\multirow{3}{*}{ViT-B/32} & 8 & 65.99$_{\text{6.95}}$ & 81.04$_{\text{1.97}}$ & \textbf{91.36$_{\text{0.16}}$} & \textminus{}29.35$_{\text{7.69}}$ & \textminus{}10.28$_{\text{2.72}}$ & \textbf{+3.25$_{\text{1.62}}$} \\
 & 14 & 59.12$_{\text{3.04}}$ & 73.50$_{\text{1.20}}$ & \textbf{84.76$_{\text{0.25}}$} & \textminus{}31.15$_{\text{3.20}}$ & \textminus{}11.24$_{\text{1.13}}$ & \textbf{\textminus{}0.87$_{\text{1.14}}$} \\
 & 20 & 61.13$_{\text{4.55}}$ & 70.22$_{\text{1.59}}$ & \textbf{83.05$_{\text{0.43}}$} & \textminus{}29.66$_{\text{4.88}}$ & \textminus{}13.51$_{\text{2.89}}$ & \textbf{\textminus{}3.63$_{\text{1.15}}$} \\
\midrule
\multirow{3}{*}{ViT-B/16} & 8 & 70.47$_{\text{7.16}}$ & 86.06$_{\text{1.83}}$ & \textbf{93.56$_{\text{0.13}}$} & \textminus{}26.58$_{\text{8.10}}$ & \textminus{}7.87$_{\text{2.43}}$ & \textbf{+2.45$_{\text{1.42}}$} \\
 & 14 & 63.40$_{\text{3.18}}$ & 79.86$_{\text{1.17}}$ & \textbf{87.55$_{\text{0.26}}$} & \textminus{}28.67$_{\text{3.38}}$ & \textminus{}8.14$_{\text{1.54}}$ & \textbf{\textminus{}0.64$_{\text{0.81}}$} \\
 & 20 & 64.64$_{\text{4.46}}$ & 77.46$_{\text{1.75}}$ & \textbf{86.16$_{\text{0.52}}$} & \textminus{}27.99$_{\text{4.83}}$ & \textminus{}10.42$_{\text{2.64}}$ & \textbf{\textminus{}3.01$_{\text{0.95}}$} \\
\midrule
\multirow{3}{*}{ViT-L/14} & 8 & 80.56$_{\text{4.45}}$ & 91.93$_{\text{1.12}}$ & \textbf{95.55$_{\text{0.05}}$} & \textminus{}17.07$_{\text{5.07}}$ & \textminus{}3.72$_{\text{1.34}}$ & \textbf{+1.42$_{\text{1.18}}$} \\
 & 14 & 69.36$_{\text{2.59}}$ & 83.13$_{\text{2.74}}$ & \textbf{90.73$_{\text{0.16}}$} & \textminus{}23.38$_{\text{2.69}}$ & \textminus{}2.77$_{\text{2.81}}$ & \textbf{+0.25$_{\text{0.59}}$} \\
 & 20 & 68.28$_{\text{3.62}}$ & 81.79$_{\text{1.33}}$ & \textbf{90.88$_{\text{0.21}}$} & \textminus{}25.45$_{\text{4.02}}$ & \textminus{}5.93$_{\text{1.83}}$ & \textbf{\textminus{}0.84$_{\text{0.99}}$} \\
\bottomrule
\end{tabular*}
\end{table*}

\paragraph{Statistical significance.}
For each backbone and stream length, we pair the final accuracies
of \ourmethod\ and each baseline by task ordering and conduct a
two-sided paired $t$-test. We apply the Bonferroni correction across
the nine settings separately for each baseline and each set of experts.
In \Cref{tab:main}, \ourmethod\ outperforms both Continual TALL Mask
and Continual EMR-Merging on every one of the $90$ streams.
The adjusted $p$-values are below $2.3\times10^{-5}$ against
Continual TALL Mask and $6.9\times10^{-7}$ against Continual EMR-Merging.

In \Cref{tab:app-controlled}, the accuracy gains over both baselines
are also significant in all nine settings, with adjusted
$p<1.1\times10^{-4}$. Against Continual EMR-Merging, \ourmethod\
wins on all ten orderings in each setting. Using $20{,}000$ paired
bootstrap resamples per setting, we obtain $95\%$ confidence
intervals for the mean gain whose smallest lower endpoint is
$3.01$ percentage points.

\subsection{Component Ablations}\label{app:full-ablation}

\Cref{tab:component-ablation} compares four reconstruction schemes
with state-matrix alignment turned off and on. With alignment off, we
keep each state matrix as stored at arrival, cropping or zero-padding
it if the rank changes. The full model uses
\Cref{eq:app-final-reconstruction}. Removing the MLP residual sets
$\widetilde{\bm R}_t=\bm 0$. Removing centering as well replaces
$\bm D_t^{(T)}$ with $\widehat{\bm\Delta}_t^{(T)}$ in both the
least-squares fit and the reconstruction. Direct reconstruction uses
$\widehat{\bm\Delta}_t^{(T)}$ alone.
\Cref{tab:app-component-ablation} reports the corresponding accuracy
and BWT for the full model and three ablations.
\begin{table*}[!t]
\centering
\caption{Component ablations on ViT-B/32. We report final average accuracy (\%)
and BWT (percentage points) over ten task orderings. Subscripts denote
sample standard deviations.}
\label{tab:app-component-ablation}
\small
\renewcommand{\arraystretch}{1.10}
\begin{tabularx}{\linewidth}{l*{4}{>{\centering\arraybackslash}X}}
\toprule
& \multicolumn{2}{c}{$K=8$}
& \multicolumn{2}{c}{$K=20$} \\
\cmidrule(lr){2-3}\cmidrule(lr){4-5}
\textbf{Configuration}
& \textbf{Acc.} & \textbf{BWT}
& \textbf{Acc.} & \textbf{BWT} \\
\midrule
\rowcolor{gray!10}
\ourmethod\ (full)
& \textbf{91.36$_{\text{0.16}}$} & \textbf{+3.25$_{\text{1.62}}$}
& \textbf{83.05$_{\text{0.43}}$} & \textbf{\textminus{}3.63$_{\text{1.15}}$} \\
\quad w/o MLP residual
& 90.16$_{\text{0.06}}$ & +2.88$_{\text{1.69}}$
& 79.11$_{\text{0.13}}$ & \textminus{}5.82$_{\text{1.27}}$ \\
\quad w/o state-matrix alignment
& 88.46$_{\text{0.96}}$ & \textminus{}0.06$_{\text{1.92}}$
& 79.37$_{\text{1.20}}$ & \textminus{}7.50$_{\text{1.61}}$ \\
\quad direct reconstruction
& 82.90$_{\text{0.24}}$ & \textminus{}6.66$_{\text{1.07}}$
& 74.34$_{\text{0.41}}$ & \textminus{}8.96$_{\text{1.65}}$ \\
\bottomrule
\end{tabularx}
\end{table*}

Removing state-matrix alignment reduces final accuracy by $2.90$ and
$3.68$ percentage points at $K=8$ and $K=20$, respectively, and BWT
by $3.31$ and $3.87$ points. Even without the MLP residual, alignment
improves accuracy by $5.44$ and $7.62$ points, respectively, as shown
in \Cref{tab:component-ablation}.

The MLP residual further improves accuracy by $1.20$ points at $K=8$
and $3.94$ points at $K=20$, with corresponding BWT gains of $0.37$
and $2.19$ points. The two components serve different purposes.
Alignment updates the coordinates of earlier states as the shared
subspaces evolve, whereas the residual retains part of the MLP update
omitted at arrival. Direct reconstruction incurs the largest accuracy
loss among the three ablations, $8.46$ and $8.71$ points, and reduces
BWT by $9.91$ and $5.33$ points, respectively.

\subsection{Alignment and Reconstruction Error}\label{app:extra-diagnostics}

\paragraph{Alternative alignment strategies.}
We compare the projection in \Cref{eq:app-state-update} with two
alternatives using the same state storage.
Orthogonal Procrustes replaces each overlap matrix by its closest
partial isometry, setting the singular values in its thin SVD to one.
Singular-vector matching uses the Hungarian algorithm to maximize the
sum of absolute inner products between matched singular vectors and
retains the sign of each matched pair.

As shown in \Cref{tab:app-align-comparison}, projection achieves
the highest accuracy at both stream lengths without the MLP residual.
The difference from Procrustes becomes more pronounced as the subspaces
evolve. After one subsequent arrival, their reconstruction errors
are $0.848$ and $0.851$, respectively. After $18$ arrivals, the errors
are $0.916$ and $1.042$.
With the MLP residual, projection also outperforms Procrustes,
achieving $91.36\pm0.16\%$ versus $90.93\pm0.26\%$ at $K=8$ and
$83.05\pm0.43\%$ versus $81.93\pm0.65\%$ at $K=20$.

\begin{table*}[!t]
\centering
\caption{Alignment strategies on ViT-B/32 without the MLP residual. Subscripts denote sample standard deviations of accuracy over ten orderings. We report normalized reconstruction error after $s-t$ subsequent arrivals. Bold indicates the best result among the continual methods. The oracle directly projects the original task vector onto the current subspaces.}
\label{tab:app-align-comparison}
\small
\begin{tabularx}{\linewidth}{l*{2}{>{\centering\arraybackslash}X}*{4}{>{\raggedleft\arraybackslash}X}}
\toprule
& \multicolumn{2}{c}{Final accuracy (\%)} & \multicolumn{4}{c}{Reconstruction error at $K=20$} \\
\cmidrule(lr){2-3}\cmidrule(lr){4-7}
Alignment & $K=8$ & $K=20$ & $s-t=1$ & $5$ & $10$ & $18$ \\
\midrule
Unaligned & 84.72$_{\text{1.11}}$ & 71.49$_{\text{0.84}}$ & 1.022 & 1.049 & 1.075 & 1.132 \\
Singular-vector matching & 85.71$_{\text{0.77}}$ & 73.17$_{\text{0.40}}$ & 0.952 & 1.051 & 1.094 & 1.189 \\
Orthogonal Procrustes & 89.93$_{\text{0.26}}$ & 78.35$_{\text{0.48}}$ & 0.851 & 0.900 & 0.943 & 1.042 \\
\rowcolor{gray!10}
Projection (\ourmethod) & \textbf{90.16$_{\text{0.06}}$} & \textbf{79.11$_{\text{0.13}}$} & \textbf{0.848} & \textbf{0.880} & \textbf{0.898} & \textbf{0.916} \\
\midrule
Oracle projection & --- & --- & 0.843 & 0.867 & 0.880 & 0.891 \\
\bottomrule
\end{tabularx}
\end{table*}

\paragraph{Reconstruction error.}
For each ordering, we consider the tracked parameter matrices $c$
for which $\bm\Delta_1^{(c)}$ is nonzero. For task $t$ after $s$
arrivals, we compute the normalized reconstruction error
\begin{equation}\label{eq:app-normalized-error}
\sqrt{\frac{\sum_c\|\bm\Delta_t^{(c)}-
\widehat{\bm\Delta}_t^{(s,c)}\|_F^2}
{\sum_c\|\bm\Delta_t^{(c)}\|_F^2}},
\end{equation}
where $\widehat{\bm\Delta}_t^{(s,c)}$ denotes the component in
\Cref{eq:app-represented-component} for matrix $c$ at step $s$.
The oracle projects $\bm\Delta_t^{(c)}$ directly onto the current
subspaces. We use the original task vectors only for offline evaluation.

For each fixed number of subsequent arrivals $s-t$, we average
\Cref{eq:app-normalized-error} over all pairs with
$2\leq t\leq s\leq20$ and then over the ten task orderings.
At $s-t=18$, only $(t,s)=(2,20)$ contributes. Alignment reduces
the error from $1.132$ to $0.916$, just $0.025$ above the oracle.

\subsection{Additional Benchmark Results}\label{app:benchmarks}

\paragraph{Vision models.}
We evaluate OPCM and NUFILT using the same ViT-B/32 experts and
ten task orderings as the three continual Merging-then-Reconstruction
methods in \Cref{tab:main}. As shown in \Cref{tab:app-fb-vision},
\ourmethod\ outperforms all four baselines at every stream length.
At $K=20$, it achieves $82.75\%$ accuracy, exceeding NUFILT
by $11.65$ percentage points.
For $K=14$ and $20$, NUFILT achieves $83.00\pm0.17\%$ and
$78.12\pm0.65\%$ on ViT-B/16 over five orderings, and
$89.19\pm0.03\%$ and $84.52\pm0.44\%$ on ViT-L/14 over three
orderings, respectively.

\begin{table}[!t]
\centering
\caption{Final average accuracy (\%) on the same ViT-B/32 experts and ten task orderings. Subscripts denote standard deviations.}
\label{tab:app-fb-vision}
\small
\setlength{\tabcolsep}{2pt}
\begin{tabularx}{\columnwidth}{l*{3}{>{\centering\arraybackslash}X}}
\toprule
Method & $K=8$ & $K=14$ & $K=20$ \\
\midrule
C.\ TALL & 63.73$_{\text{4.96}}$ & 59.77$_{\text{2.99}}$ & 60.66$_{\text{3.16}}$ \\
C.\ EMR & 72.25$_{\text{1.63}}$ & 59.70$_{\text{1.27}}$ & 53.61$_{\text{1.18}}$ \\
OPCM & 75.68$_{\text{0.50}}$ & 71.99$_{\text{0.27}}$ & 65.61$_{\text{0.19}}$ \\
NUFILT & 83.69$_{\text{0.21}}$ & 78.14$_{\text{0.18}}$ & 71.10$_{\text{0.88}}$ \\
\rowcolor{gray!10}
\ourmethod & \textbf{88.93$_{\text{0.29}}$} & \textbf{85.24$_{\text{0.24}}$} & \textbf{82.75$_{\text{0.52}}$} \\
\bottomrule
\end{tabularx}
\end{table}

\paragraph{Backward transfer.}
The first task is initially represented at the provisional rank in
\Cref{app:rank-schedule}. To examine its contribution to BWT,
we separate the $t=1$ term in \Cref{eq:exp-bwt} from the sum over
$t=2,\ldots,K-1$, dividing both by $K-1$.
In all four settings with positive mean BWT, the gain on the first
task outweighs the net loss on the remaining earlier tasks.
For example, on ViT-B/32 at $K=8$, the two contributions are
$+3.24$ and $-0.40$ percentage points, yielding a BWT of $+2.84$.

\paragraph{Generalization to language models.}
We merge eight Flan-T5-base experts from FusionBench using the settings
in \Cref{tab:hyperparams}. We count tied weights once, apply the MLP
residual to the feed-forward matrices, and use running means for
relative attention biases. The alphabetical order is CoLA, MNLI, MRPC,
QNLI, QQP, RTE, SST-2, and STS-B. We evaluate on the validation splits,
using the matched split for MNLI. We multiply the Spearman correlation
for STS-B and exact-match accuracies for the other seven tasks by
$100$ and report their mean.

In the alphabetical order used in \Cref{sec:exp-ablation},
\ourmethod\ achieves an average GLUE score of $85.10$, outperforming
NUFILT and OPCM by $1.27$ and $4.54$ points, respectively.
The same ranking holds over the three random orderings shared by
these methods in \Cref{tab:app-glue}. Across ten random orderings
with seeds $42$--$51$, the mean score of \ourmethod\ is $85.16$
with a standard deviation of $0.09$.

\begin{table}[!t]
\centering
\caption{Average GLUE scores on Flan-T5-base. The last column reports the mean and standard deviation over three common random orderings with seeds $42$--$44$.}
\label{tab:app-glue}
\small
\setlength{\tabcolsep}{3pt}
\begin{tabularx}{\columnwidth}{l*{2}{>{\centering\arraybackslash}X}}
\toprule
Method & Alphabetical & Random \\
\midrule
Individual models & 86.37 & --- \\
\midrule
OPCM & 80.56 & 80.60$_{\text{0.07}}$ \\
NUFILT & 83.83 & 84.00$_{\text{0.16}}$ \\
\rowcolor{gray!10}
\ourmethod & \textbf{85.10} & \textbf{85.13$_{\text{0.11}}$} \\
\bottomrule
\end{tabularx}
\end{table}

\paragraph{Task identity inference.}
By default, the task identity selects the state matrices used for
reconstruction. We study two training-free strategies for inferring
this choice on ViT-B/32. For each of the $24$ MLP weight matrices,
we take the leading eight right singular vectors of each task's
$\widehat{\bm\Delta}_t^{(K)}+\widetilde{\bm R}_t$.
The token-wise strategy projects each input token onto the resulting
subspaces and selects the MLP correction with the largest projection
norm.

The image-wise strategy first runs the shared model. At each MLP
matrix, it normalizes the projection norm by the input norm and then
averages the scores over tokens and layers. It reconstructs the full
model for the highest-scoring task.
As shown in \Cref{tab:app-routing}, both strategies exceed the
NUFILT accuracies reported in \Cref{tab:main} at all three stream lengths.

\begin{table}[!t]
\centering
\caption{Final accuracy (\%) with training-free routing on ViT-B/32.
We use seeds $42$--$51$ for token-wise routing and $42$--$44$ for
image-wise routing. Subscripts denote standard deviations.}
\label{tab:app-routing}
\small
\setlength{\tabcolsep}{1.5pt}
\begin{tabular*}{\columnwidth}{@{\extracolsep{\fill}}lccc@{}}
\toprule
Router & $K=8$ & $K=14$ & $K=20$ \\
\midrule
Token-wise & 86.98$_{\text{0.39}}$ & 81.72$_{\text{0.35}}$ & 75.22$_{\text{1.31}}$ \\
Image-wise & 88.42$_{\text{0.24}}$ & 81.34$_{\text{0.32}}$ & 79.16$_{\text{0.13}}$ \\
\bottomrule
\end{tabular*}
\end{table}

\subsection{Rank and Hyperparameter Sensitivity}\label{app:sensitivity}

\paragraph{Rank budget.}
We vary the squared-rank budget $R_0$ in \Cref{eq:app-rank-schedule}
while keeping the other hyperparameters fixed.
As shown in \Cref{tab:app-rank}, halving the budget reduces storage
from $2.77$M to $1.89$M parameters per task while decreasing final
accuracy by only $0.31$ percentage points. Doubling the budget increases
storage to $4.12$M parameters per task and improves accuracy by
$0.21$ points.

\begin{table}[!t]
\centering
\caption{Final accuracy (\%) on ViT-B/32 at $K=20$. Subscripts denote standard deviations over ten orderings. Storage is the number of parameters per task for full \ourmethod.}
\label{tab:app-rank}
\small
\setlength{\tabcolsep}{2pt}
\begin{tabularx}{\columnwidth}{l*{3}{>{\raggedleft\arraybackslash}X}}
\toprule
Budget & Full \ourmethod & No residual & Storage \\
\midrule
$0.5R_0$ & 82.74$_{\text{0.50}}$ & 78.17$_{\text{0.11}}$ & 1.89M \\
\rowcolor{gray!10}
$R_0$ & 83.05$_{\text{0.43}}$ & 79.11$_{\text{0.13}}$ & 2.77M \\
$2R_0$ & 83.26$_{\text{0.38}}$ & 80.02$_{\text{0.13}}$ & 4.12M \\
\bottomrule
\end{tabularx}
\end{table}

\paragraph{Hyperparameter sensitivity.}
We vary one hyperparameter at a time on ViT-B/32 with $K=8$ and $20$
using three common task orderings. For each task, we use the validation
split held out during fine-tuning ($10\%$ of the training set, capped at
$5{,}000$ images, with seed $0$).
The default validation accuracies are $91.32\pm0.20\%$ and
$83.55\pm0.57\%$. \Cref{tab:app-val-sensitivity} reports changes relative to
the defaults. The upper bound $\beta_{\max}=1$ performs best among the tested
upper bounds. Varying $\eta$ from its default of $0.95$ to $0.90$
or $0.98$ changes validation accuracy by at most $0.04$ percentage
points. Increasing the residual fraction or the rank budget improves
accuracy at the cost of additional storage.

\begin{table}[t]
\centering
\caption{Changes in validation accuracy (percentage points) from the default settings on ViT-B/32.}
\label{tab:app-val-sensitivity}
\small
\begin{tabular}{lrr}
\toprule
Setting & $K=8$ & $K=20$ \\
\midrule
$\beta_{\max}=0.8$ & $-0.03$ & $-0.38$ \\
$\beta_{\max}=1.5$ & $-1.11$ & $-0.20$ \\
$\eta=0.90$ & $-0.02$ & $+0.03$ \\
$\eta=0.98$ & $-0.04$ & $+0.03$ \\
$\rho=0.125$ & $-0.31$ & $-0.41$ \\
$\rho=0.5$ & $+0.13$ & $+0.41$ \\
Budget $\times0.5$ & $-0.47$ & $-0.20$ \\
Budget $\times2$ & $+0.14$ & $+0.34$ \\
\bottomrule
\end{tabular}
\end{table}

\subsection{Synthetic 100-Task Stream}\label{app:synthetic}

We generate $100$ task vectors in five families of equal size.
Each task has the $48$ attention and MLP weight matrices of the twelve
ViT-B/32 transformer blocks. We construct each matrix from a shared
rank-$32$ component, a family-specific rank-$32$ component, a
task-specific rank-$64$ component, and Gaussian noise. The low-rank
components have independent orthonormal left and right singular vectors
obtained by QR decomposition of Gaussian matrices, with singular values
proportional to $i^{-0.8}$ for index $i$. We normalize each of the four
components to unit Frobenius norm, weight them by
$\sqrt{0.02}$, $\sqrt{0.04}$, $\sqrt{0.69}$, and $\sqrt{0.25}$,
respectively, and scale their sum by $10^{-3}$.

Using seed $0$, we evaluate the same $100$ tasks in random order
and in blocks of $20$ tasks from the same family. For each ordering,
\Cref{tab:app-synthetic} reports the reconstruction error of the task
that arrives second. After $98$ subsequent arrivals, the error of
\ourmethod\ exceeds the oracle error by $0.025$ in the random order
and $0.027$ in the blocked order. The gap is at most $0.037$ across
the measured trajectories. In the random order, each arrival takes
$2.48$ seconds on average and adds approximately $2.74$M parameters.

\begin{table}[!t]
\centering
\caption{Normalized reconstruction error after 98 subsequent arrivals
and average merge time per arrival on an RTX 5090.}
\label{tab:app-synthetic}
\small
\begin{tabular*}{\columnwidth}{@{\extracolsep{\fill}}lrrr r@{}}
\toprule
Order & Unaligned & \ourmethod & Oracle & Time \\
\midrule
Random & 1.230 & \textbf{0.966} & 0.941 & 2.48 s \\
Blocked & 1.230 & \textbf{0.968} & 0.941 & 2.47 s \\
\bottomrule
\end{tabular*}
\end{table}

\subsection{Per-Task Accuracy at $K=20$}\label{app:pertask}

\paragraph{Main comparisons.}
\Cref{tab:app-fb-tasks} breaks down the $K=20$ results in
\Cref{tab:main} by task. Across the three backbones, \ourmethod\
achieves higher mean accuracy than Continual EMR-Merging in all
$60$ task--backbone combinations and higher accuracy than Continual
TALL Mask in $59$ of them. The only exception is Oxford-IIIT Pet on
ViT-B/32, where Continual TALL Mask achieves $87.02\%$ and
\ourmethod\ achieves $85.60\%$.

\begin{table*}[!t]
\centering
\caption{Per-task final accuracy (\%) at $K=20$ for the three continual Merging-then-Reconstruction methods in \Cref{tab:main}. Subscripts denote sample standard deviations over ten task orderings. Bold indicates the best mean for each task and backbone.}
\label{tab:app-fb-tasks}
\small
\setlength{\tabcolsep}{1.7pt}
\begin{tabularx}{\linewidth}{l*{9}{>{\raggedleft\arraybackslash}X}}
\toprule
& \multicolumn{3}{c}{\textbf{ViT-B/32}} & \multicolumn{3}{c}{\textbf{ViT-B/16}} & \multicolumn{3}{c}{\textbf{ViT-L/14}} \\
\cmidrule(lr){2-4}\cmidrule(lr){5-7}\cmidrule(lr){8-10}
Task & C.\ TALL & C.\ EMR & \ourmethod & C.\ TALL & C.\ EMR & \ourmethod & C.\ TALL & C.\ EMR & \ourmethod \\
\midrule
SUN397 & 29.08$_{\text{25.59}}$ & 29.76$_{\text{4.21}}$ & \textbf{65.79$_{\text{0.41}}$} & 42.36$_{\text{29.30}}$ & 36.39$_{\text{3.69}}$ & \textbf{71.87$_{\text{0.48}}$} & 42.28$_{\text{32.26}}$ & 50.46$_{\text{5.45}}$ & \textbf{79.56$_{\text{0.62}}$} \\
Stanford Cars & 41.11$_{\text{31.74}}$ & 17.43$_{\text{3.67}}$ & \textbf{50.69$_{\text{6.18}}$} & 49.55$_{\text{34.86}}$ & 18.50$_{\text{4.53}}$ & \textbf{51.24$_{\text{5.68}}$} & 55.93$_{\text{40.14}}$ & 31.20$_{\text{6.45}}$ & \textbf{84.14$_{\text{3.34}}$} \\
RESISC45 & 61.90$_{\text{37.98}}$ & 58.61$_{\text{8.37}}$ & \textbf{88.67$_{\text{2.32}}$} & 63.23$_{\text{37.21}}$ & 49.43$_{\text{7.43}}$ & \textbf{92.30$_{\text{0.91}}$} & 58.42$_{\text{46.89}}$ & 44.47$_{\text{4.34}}$ & \textbf{95.10$_{\text{0.80}}$} \\
EuroSAT & 68.11$_{\text{35.97}}$ & 67.55$_{\text{5.25}}$ & \textbf{95.21$_{\text{1.55}}$} & 64.28$_{\text{39.49}}$ & 48.20$_{\text{6.39}}$ & \textbf{96.01$_{\text{1.23}}$} & 66.73$_{\text{36.79}}$ & 54.29$_{\text{5.61}}$ & \textbf{97.84$_{\text{0.29}}$} \\
SVHN & 80.38$_{\text{31.78}}$ & 77.40$_{\text{6.87}}$ & \textbf{96.16$_{\text{1.29}}$} & 80.20$_{\text{31.44}}$ & 72.79$_{\text{4.51}}$ & \textbf{95.85$_{\text{1.49}}$} & 79.62$_{\text{34.91}}$ & 79.86$_{\text{5.11}}$ & \textbf{97.35$_{\text{0.64}}$} \\
GTSRB & 50.43$_{\text{45.52}}$ & 65.20$_{\text{9.65}}$ & \textbf{96.63$_{\text{1.99}}$} & 55.01$_{\text{43.85}}$ & 62.65$_{\text{10.84}}$ & \textbf{96.74$_{\text{2.43}}$} & 48.66$_{\text{47.15}}$ & 63.73$_{\text{6.91}}$ & \textbf{98.50$_{\text{0.90}}$} \\
MNIST & 80.70$_{\text{34.62}}$ & 95.80$_{\text{0.90}}$ & \textbf{99.38$_{\text{0.07}}$} & 77.37$_{\text{36.66}}$ & 93.01$_{\text{1.12}}$ & \textbf{99.48$_{\text{0.12}}$} & 70.79$_{\text{36.74}}$ & 62.76$_{\text{28.20}}$ & \textbf{99.46$_{\text{0.07}}$} \\
DTD & 56.13$_{\text{19.65}}$ & 33.80$_{\text{1.96}}$ & \textbf{68.91$_{\text{1.66}}$} & 57.33$_{\text{17.32}}$ & 38.41$_{\text{2.22}}$ & \textbf{73.75$_{\text{2.53}}$} & 61.42$_{\text{24.83}}$ & 36.83$_{\text{1.30}}$ & \textbf{81.40$_{\text{0.79}}$} \\
\midrule
Flowers102 & 54.15$_{\text{31.53}}$ & 7.53$_{\text{8.07}}$ & \textbf{67.57$_{\text{1.88}}$} & 59.84$_{\text{39.26}}$ & 29.43$_{\text{3.60}}$ & \textbf{83.97$_{\text{3.73}}$} & 67.71$_{\text{44.78}}$ & 36.04$_{\text{3.68}}$ & \textbf{96.61$_{\text{0.45}}$} \\
PCAM & 62.31$_{\text{16.18}}$ & 58.33$_{\text{2.03}}$ & \textbf{87.30$_{\text{1.26}}$} & 68.82$_{\text{17.02}}$ & 74.51$_{\text{1.27}}$ & \textbf{90.70$_{\text{0.72}}$} & 64.39$_{\text{18.82}}$ & 59.01$_{\text{1.80}}$ & \textbf{88.46$_{\text{0.67}}$} \\
FER2013 & 43.17$_{\text{23.04}}$ & 48.22$_{\text{2.56}}$ & \textbf{64.05$_{\text{1.85}}$} & 47.46$_{\text{24.10}}$ & 53.46$_{\text{2.41}}$ & \textbf{69.98$_{\text{0.66}}$} & 55.08$_{\text{20.51}}$ & 47.08$_{\text{4.35}}$ & \textbf{73.93$_{\text{0.54}}$} \\
Oxford-IIIT Pet & \textbf{87.02$_{\text{2.40}}$} & 23.77$_{\text{10.23}}$ & 85.60$_{\text{0.25}}$ & 82.38$_{\text{21.99}}$ & 73.03$_{\text{3.58}}$ & \textbf{92.97$_{\text{0.12}}$} & 81.08$_{\text{28.23}}$ & 67.48$_{\text{6.84}}$ & \textbf{95.79$_{\text{0.11}}$} \\
STL-10 & 88.15$_{\text{17.66}}$ & 80.05$_{\text{1.63}}$ & \textbf{96.30$_{\text{0.06}}$} & 85.42$_{\text{21.27}}$ & 89.41$_{\text{0.27}}$ & \textbf{97.66$_{\text{0.10}}$} & 91.80$_{\text{19.87}}$ & 86.70$_{\text{3.11}}$ & \textbf{99.28$_{\text{0.02}}$} \\
CIFAR-100 & 52.49$_{\text{39.66}}$ & 49.51$_{\text{9.41}}$ & \textbf{78.81$_{\text{3.00}}$} & 53.78$_{\text{40.24}}$ & 55.97$_{\text{9.15}}$ & \textbf{81.66$_{\text{2.07}}$} & 55.70$_{\text{43.94}}$ & 54.32$_{\text{6.56}}$ & \textbf{89.26$_{\text{1.19}}$} \\
\midrule
CIFAR-10 & 52.99$_{\text{39.80}}$ & 78.71$_{\text{5.46}}$ & \textbf{95.81$_{\text{0.42}}$} & 51.12$_{\text{43.06}}$ & 83.60$_{\text{3.41}}$ & \textbf{97.11$_{\text{0.28}}$} & 50.88$_{\text{43.04}}$ & 86.48$_{\text{2.61}}$ & \textbf{98.47$_{\text{0.10}}$} \\
Food-101 & 36.41$_{\text{34.51}}$ & 28.14$_{\text{4.01}}$ & \textbf{73.59$_{\text{1.05}}$} & 42.85$_{\text{35.51}}$ & 48.17$_{\text{7.10}}$ & \textbf{86.23$_{\text{0.70}}$} & 47.31$_{\text{41.98}}$ & 51.81$_{\text{3.73}}$ & \textbf{93.08$_{\text{0.13}}$} \\
Fashion-MNIST & 65.47$_{\text{31.45}}$ & 78.46$_{\text{4.01}}$ & \textbf{91.33$_{\text{2.20}}$} & 65.33$_{\text{31.70}}$ & 80.55$_{\text{2.99}}$ & \textbf{93.03$_{\text{0.89}}$} & 63.30$_{\text{33.91}}$ & 83.52$_{\text{3.62}}$ & \textbf{94.38$_{\text{0.47}}$} \\
EMNIST & 75.38$_{\text{23.72}}$ & 54.88$_{\text{10.40}}$ & \textbf{90.10$_{\text{3.82}}$} & 71.84$_{\text{31.80}}$ & 71.16$_{\text{11.91}}$ & \textbf{93.26$_{\text{0.80}}$} & 72.07$_{\text{28.30}}$ & 45.27$_{\text{10.25}}$ & \textbf{92.96$_{\text{1.52}}$} \\
KMNIST & 63.91$_{\text{32.29}}$ & 57.16$_{\text{15.84}}$ & \textbf{93.59$_{\text{5.72}}$} & 66.08$_{\text{39.29}}$ & 77.01$_{\text{15.11}}$ & \textbf{95.66$_{\text{2.40}}$} & 51.36$_{\text{38.09}}$ & 32.99$_{\text{16.06}}$ & \textbf{96.81$_{\text{1.02}}$} \\
Rendered SST-2 & 63.89$_{\text{9.85}}$ & 61.86$_{\text{3.30}}$ & \textbf{69.57$_{\text{0.85}}$} & 66.63$_{\text{10.83}}$ & 58.22$_{\text{3.20}}$ & \textbf{73.69$_{\text{0.56}}$} & 63.71$_{\text{13.93}}$ & 56.88$_{\text{3.76}}$ & \textbf{79.79$_{\text{0.43}}$} \\
\midrule
\rowcolor{gray!10}
Average & 60.66$_{\text{3.16}}$ & 53.61$_{\text{1.18}}$ & \textbf{82.75$_{\text{0.52}}$} & 62.54$_{\text{4.26}}$ & 60.70$_{\text{1.22}}$ & \textbf{86.66$_{\text{0.39}}$} & 62.41$_{\text{4.04}}$ & 56.56$_{\text{1.93}}$ & \textbf{91.61$_{\text{0.21}}$} \\
\bottomrule
\end{tabularx}
\end{table*}

Averaged over the $20$ tasks, \ourmethod\ achieves $82.75\%$,
$86.66\%$, and $91.61\%$ accuracy on ViT-B/32, ViT-B/16, and
ViT-L/14, respectively. Moving from ViT-B/32 to ViT-L/14 improves
accuracy on all $20$ tasks. The largest gains are on Stanford Cars
and Flowers102, where accuracy increases from $50.69\%$ to $84.14\%$
and from $67.57\%$ to $96.61\%$, respectively.

\paragraph{Controlled comparisons.}
\Cref{tab:pertask-b32,tab:pertask-b16,tab:pertask-l14} report the
per-task results of the three methods in \Cref{tab:app-controlled}
over the same ten task orderings. \ourmethod\ outperforms Continual
EMR-Merging on $20$, $19$, and $19$ tasks on ViT-B/32, ViT-B/16,
and ViT-L/14, respectively. Both exceptions occur on FER2013.

\paragraph{Task-level retention.}
BWT measures the average change in accuracy on earlier tasks.
To examine how well \ourmethod\ preserves individual tasks, we also
report the lowest final accuracy across all $K$ tasks and the largest
drop $a_t(t)-a_t(K)$ over $t<K$. For each ordering, we compute these
two quantities and then average them over the ten orderings.

As shown in \Cref{tab:app-retention}, \ourmethod\ improves the
worst-task accuracy over Continual EMR-Merging on all three backbones
in both experiments. The difference is particularly pronounced on
ViT-L/14 in the main comparison. \ourmethod\ increases the worst-task
accuracy from $24.11\%$ to $73.93\%$ and reduces the maximum drop
from $67.61$ to $6.62$ percentage points. In the controlled comparisons,
the reduction in the maximum drop ranges from $29.61$ to $36.96$
points.

\begin{table}[!t]
\centering
\caption{Worst-task accuracy (\%) and maximum accuracy drop (percentage points) at $K=20$. We average the two statistics over ten task orderings.}
\label{tab:app-retention}
\small
\setlength{\tabcolsep}{2pt}
\begin{tabular*}{\columnwidth}{@{\extracolsep{\fill}}lrrrr@{}}
\toprule
& \multicolumn{2}{c}{Worst accuracy} & \multicolumn{2}{c}{Max.\ drop} \\
\cmidrule(lr){2-3}\cmidrule(lr){4-5}
Backbone & C.\ EMR & \ourmethod & C.\ EMR & \ourmethod \\
\midrule
\multicolumn{5}{l}{\textit{Main comparisons} (\Cref{tab:main,tab:bwt})} \\
ViT-B/32 & 6.76 & \textbf{50.69} & 58.73 & \textbf{19.86} \\
ViT-B/16 & 18.50 & \textbf{51.24} & 57.92 & \textbf{22.86} \\
ViT-L/14 & 24.11 & \textbf{73.93} & 67.61 & \textbf{6.62} \\
\midrule
\multicolumn{5}{l}{\textit{Controlled comparisons} (\Cref{tab:app-controlled})} \\
ViT-B/32 & 27.49 & \textbf{39.72} & 57.91 & \textbf{21.48} \\
ViT-B/16 & 31.40 & \textbf{39.32} & 56.14 & \textbf{19.18} \\
ViT-L/14 & 20.92 & \textbf{44.89} & 39.32 & \textbf{9.71} \\
\bottomrule
\end{tabular*}
\end{table}

\begin{table*}[!t]
\centering
\caption{Per-task final accuracy (\%) on ViT-B/32 at $K=20$ in the controlled comparisons of \Cref{tab:app-controlled}, averaged over ten task orderings.}
\label{tab:pertask-b32}
\small
\setlength{\tabcolsep}{2.0pt}
\renewcommand{\arraystretch}{1.05}
\begin{tabularx}{\linewidth}{l*{10}{>{\centering\arraybackslash}X}}
\toprule
\textbf{Method} & \textbf{SUN} & \textbf{Cars} & \textbf{RES} & \textbf{Euro} & \textbf{SVHN} & \textbf{GTS} & \textbf{MNI} & \textbf{DTD} & \textbf{Flw} & \textbf{PCAM} \\
\midrule
C.\ TALL & 30.6 & 35.2 & 59.3 & 68.1 & 78.9 & 50.1 & 77.7 & 61.9 & 57.6 & 68.2 \\
C.\ EMR & 44.9 & 35.9 & 71.1 & 80.3 & 85.1 & 74.4 & 97.4 & 66.1 & 50.5 & 74.1 \\
\midrule
\rowcolor{gray!10}
\ourmethod & 62.7 & 45.9 & 87.5 & 96.1 & 95.6 & 94.9 & 99.4 & 87.7 & 79.0 & 84.6 \\
\bottomrule
\end{tabularx}
\par\medskip
\begin{tabularx}{\linewidth}{l*{10}{>{\centering\arraybackslash}X}}
\toprule
\textbf{Method} & \textbf{FER} & \textbf{Pet} & \textbf{STL} & \textbf{C100} & \textbf{C10} & \textbf{Fd101} & \textbf{FMN} & \textbf{EMN} & \textbf{KMN} & \textbf{SST2} \\
\midrule
C.\ TALL & 34.8 & 77.6 & 88.4 & 51.4 & 51.8 & 44.4 & 68.1 & 88.2 & 66.6 & 63.4 \\
C.\ EMR & 38.7 & 79.8 & 89.7 & 57.1 & 87.5 & 52.0 & 85.9 & 98.0 & 72.2 & 63.6 \\
\midrule
\rowcolor{gray!10}
\ourmethod & 40.3 & 86.8 & 96.7 & 76.1 & 95.4 & 75.1 & 92.4 & 99.6 & 93.8 & 71.1 \\
\bottomrule
\end{tabularx}
\end{table*}

\begin{table*}[!t]
\centering
\caption{Per-task final accuracy (\%) on ViT-B/16 at $K=20$ in the controlled comparisons of \Cref{tab:app-controlled}, averaged over ten task orderings.}
\label{tab:pertask-b16}
\small
\setlength{\tabcolsep}{2.0pt}
\renewcommand{\arraystretch}{1.05}
\begin{tabularx}{\linewidth}{l*{10}{>{\centering\arraybackslash}X}}
\toprule
\textbf{Method} & \textbf{SUN} & \textbf{Cars} & \textbf{RES} & \textbf{Euro} & \textbf{SVHN} & \textbf{GTS} & \textbf{MNI} & \textbf{DTD} & \textbf{Flw} & \textbf{PCAM} \\
\midrule
C.\ TALL & 36.8 & 44.9 & 61.8 & 67.6 & 81.4 & 54.8 & 77.1 & 64.6 & 60.5 & 72.0 \\
C.\ EMR & 55.7 & 56.7 & 79.2 & 91.1 & 92.5 & 85.0 & 98.6 & 71.8 & 57.8 & 83.4 \\
\midrule
\rowcolor{gray!10}
\ourmethod & 67.7 & 59.9 & 92.2 & 97.1 & 96.5 & 96.6 & 99.5 & 89.8 & 84.2 & 86.0 \\
\bottomrule
\end{tabularx}
\par\medskip
\begin{tabularx}{\linewidth}{l*{10}{>{\centering\arraybackslash}X}}
\toprule
\textbf{Method} & \textbf{FER} & \textbf{Pet} & \textbf{STL} & \textbf{C100} & \textbf{C10} & \textbf{Fd101} & \textbf{FMN} & \textbf{EMN} & \textbf{KMN} & \textbf{SST2} \\
\midrule
C.\ TALL & 35.4 & 87.3 & 93.8 & 54.5 & 53.2 & 51.9 & 69.1 & 93.6 & 65.9 & 66.5 \\
C.\ EMR & 41.3 & 89.0 & 95.5 & 65.4 & 90.3 & 69.1 & 88.0 & 98.4 & 69.3 & 71.0 \\
\midrule
\rowcolor{gray!10}
\ourmethod & 39.3 & 92.3 & 97.7 & 79.9 & 96.7 & 83.4 & 93.6 & 99.7 & 93.8 & 77.4 \\
\bottomrule
\end{tabularx}
\end{table*}

\begin{table*}[!t]
\centering
\caption{Per-task final accuracy (\%) on ViT-L/14 at $K=20$ in the controlled comparisons of \Cref{tab:app-controlled}, averaged over ten task orderings.}
\label{tab:pertask-l14}
\small
\setlength{\tabcolsep}{2.0pt}
\renewcommand{\arraystretch}{1.05}
\begin{tabularx}{\linewidth}{l*{10}{>{\centering\arraybackslash}X}}
\toprule
\textbf{Method} & \textbf{SUN} & \textbf{Cars} & \textbf{RES} & \textbf{Euro} & \textbf{SVHN} & \textbf{GTS} & \textbf{MNI} & \textbf{DTD} & \textbf{Flw} & \textbf{PCAM} \\
\midrule
C.\ TALL & 49.6 & 54.6 & 63.5 & 68.2 & 82.3 & 59.0 & 75.9 & 71.6 & 67.2 & 71.7 \\
C.\ EMR & 71.7 & 72.6 & 86.3 & 90.8 & 93.7 & 89.0 & 99.2 & 81.8 & 26.6 & 81.7 \\
\midrule
\rowcolor{gray!10}
\ourmethod & 77.7 & 79.3 & 94.6 & 99.1 & 97.0 & 98.2 & 99.6 & 96.3 & 92.6 & 88.4 \\
\bottomrule
\end{tabularx}
\par\medskip
\begin{tabularx}{\linewidth}{l*{10}{>{\centering\arraybackslash}X}}
\toprule
\textbf{Method} & \textbf{FER} & \textbf{Pet} & \textbf{STL} & \textbf{C100} & \textbf{C10} & \textbf{Fd101} & \textbf{FMN} & \textbf{EMN} & \textbf{KMN} & \textbf{SST2} \\
\midrule
C.\ TALL & 37.2 & 93.1 & 93.6 & 58.4 & 59.7 & 60.3 & 71.1 & 87.3 & 68.5 & 72.7 \\
C.\ EMR & 46.8 & 93.5 & 97.2 & 75.8 & 95.4 & 84.1 & 89.6 & 99.5 & 80.6 & 79.7 \\
\midrule
\rowcolor{gray!10}
\ourmethod & 44.9 & 95.6 & 99.3 & 87.8 & 98.6 & 93.0 & 94.5 & 99.8 & 97.3 & 84.0 \\
\bottomrule
\end{tabularx}
\end{table*}

\subsection{Accuracy Across the Stream}\label{app:seqacc}

\Cref{tab:seqacc-K8,tab:seqacc-K14,tab:seqacc-K20} report the
accuracy of the three methods in \Cref{tab:app-controlled} throughout
the stream. At step $s$, we compute $\frac{1}{s}\sum_{t=1}^{s}a_t(s)$
for each ordering and report the mean and sample standard deviation
over the ten orderings. At $s=K$, this gives the final average accuracy
in \Cref{tab:app-controlled}.

At the first arrival, Continual TALL Mask and Continual EMR-Merging
both recover the individual expert, whereas \ourmethod\ uses the
provisional rank. At the second arrival, \ourmethod\ determines the
layer-wise ranks and aligns the first task's state matrices with the new
principal subspaces. On ViT-B/32 with $K=8$, its average accuracy
rises from $67.29\%$ to $93.98\%$ and remains above $91\%$
thereafter. The standard deviation across orderings decreases from
$8.21$ percentage points at the first arrival to $0.16$ at the last.

From the second arrival onward, \ourmethod\ achieves the highest
mean accuracy of the three methods at every step in all nine
settings. Moreover, its advantage over Continual EMR-Merging becomes
more pronounced as the stream grows. For example, on ViT-B/32 with
$K=20$, the gap increases from $1.74$ percentage points at the second
arrival to $12.83$ at the last.

\begin{table*}[!t]
\centering
\caption{Average accuracy (\%) over all tasks seen after each arrival in the controlled comparisons at $K=8$. Subscripts denote sample standard deviations over ten task orderings.}
\label{tab:seqacc-K8}
\small
\setlength{\tabcolsep}{2.0pt}
\renewcommand{\arraystretch}{1.05}
\begin{tabularx}{\linewidth}{ll*{8}{>{\centering\arraybackslash}X}}
\toprule
\textbf{Backbone} & \textbf{Method} & \textbf{1} & \textbf{2} & \textbf{3} & \textbf{4} & \textbf{5} & \textbf{6} & \textbf{7} & \textbf{8} \\
\midrule
\multirow{3}{*}{ViT-B/32} & C.\ TALL & 96.41$_{\text{7.51}}$ & 91.89$_{\text{5.94}}$ & 85.23$_{\text{5.72}}$ & 80.61$_{\text{7.46}}$ & 75.28$_{\text{9.58}}$ & 71.93$_{\text{9.76}}$ & 68.75$_{\text{9.45}}$ & 65.99$_{\text{6.95}}$ \\
 & C.\ EMR & 96.41$_{\text{7.51}}$ & 93.80$_{\text{5.17}}$ & 90.76$_{\text{3.76}}$ & 88.01$_{\text{5.73}}$ & 86.02$_{\text{5.45}}$ & 84.80$_{\text{4.62}}$ & 83.05$_{\text{3.56}}$ & 81.04$_{\text{1.97}}$ \\
\rowcolor{gray!10}
 & \ourmethod & 67.29$_{\text{8.21}}$ & 93.98$_{\text{4.78}}$ & 94.11$_{\text{3.91}}$ & 92.83$_{\text{5.17}}$ & 92.20$_{\text{3.73}}$ & 92.62$_{\text{2.89}}$ & 92.11$_{\text{1.89}}$ & 91.36$_{\text{0.16}}$ \\
\midrule
\multirow{3}{*}{ViT-B/16} & C.\ TALL & 96.93$_{\text{6.44}}$ & 94.07$_{\text{5.26}}$ & 89.35$_{\text{4.91}}$ & 85.28$_{\text{5.96}}$ & 80.99$_{\text{6.62}}$ & 77.58$_{\text{7.20}}$ & 73.83$_{\text{8.36}}$ & 70.47$_{\text{7.16}}$ \\
 & C.\ EMR & 96.93$_{\text{6.44}}$ & 95.33$_{\text{4.32}}$ & 93.48$_{\text{3.27}}$ & 91.40$_{\text{4.27}}$ & 89.91$_{\text{4.14}}$ & 88.99$_{\text{3.53}}$ & 87.39$_{\text{2.67}}$ & 86.06$_{\text{1.83}}$ \\
\rowcolor{gray!10}
 & \ourmethod & 74.33$_{\text{8.26}}$ & 95.44$_{\text{3.99}}$ & 95.47$_{\text{3.18}}$ & 94.73$_{\text{3.78}}$ & 94.21$_{\text{2.75}}$ & 94.42$_{\text{2.17}}$ & 93.98$_{\text{1.34}}$ & 93.56$_{\text{0.13}}$ \\
\midrule
\multirow{3}{*}{ViT-L/14} & C.\ TALL & 97.46$_{\text{5.46}}$ & 96.21$_{\text{3.65}}$ & 94.22$_{\text{3.09}}$ & 92.08$_{\text{3.19}}$ & 89.73$_{\text{3.41}}$ & 86.59$_{\text{3.51}}$ & 83.30$_{\text{4.37}}$ & 80.56$_{\text{4.45}}$ \\
 & C.\ EMR & 97.46$_{\text{5.46}}$ & 96.60$_{\text{3.35}}$ & 95.87$_{\text{2.66}}$ & 94.88$_{\text{2.98}}$ & 93.96$_{\text{2.40}}$ & 93.55$_{\text{1.88}}$ & 92.54$_{\text{1.36}}$ & 91.93$_{\text{1.12}}$ \\
\rowcolor{gray!10}
 & \ourmethod & 85.69$_{\text{9.56}}$ & 96.61$_{\text{3.27}}$ & 96.62$_{\text{2.57}}$ & 96.22$_{\text{2.78}}$ & 95.80$_{\text{2.06}}$ & 95.98$_{\text{1.59}}$ & 95.71$_{\text{0.87}}$ & 95.55$_{\text{0.05}}$ \\
\bottomrule
\end{tabularx}
\end{table*}

\begin{table*}[!t]
\centering
\caption{Average accuracy (\%) over all tasks seen after each arrival in the controlled comparisons at $K=14$. Subscripts denote sample standard deviations over ten task orderings.}
\label{tab:seqacc-K14}
\small
\setlength{\tabcolsep}{2.0pt}
\renewcommand{\arraystretch}{1.05}
\begin{tabularx}{\linewidth}{ll*{7}{>{\centering\arraybackslash}X}}
\toprule
\textbf{Backbone} & \textbf{Method} & \textbf{1} & \textbf{2} & \textbf{3} & \textbf{4} & \textbf{5} & \textbf{6} & \textbf{7} \\
\midrule
\multirow{3}{*}{ViT-B/32} & C.\ TALL & 92.84$_{\text{7.26}}$ & 86.58$_{\text{9.22}}$ & 80.96$_{\text{16.14}}$ & 74.90$_{\text{13.19}}$ & 70.61$_{\text{9.50}}$ & 69.87$_{\text{7.08}}$ & 67.03$_{\text{4.86}}$ \\
 & C.\ EMR & 92.84$_{\text{7.26}}$ & 88.38$_{\text{7.71}}$ & 84.96$_{\text{12.19}}$ & 82.72$_{\text{9.25}}$ & 80.28$_{\text{6.59}}$ & 80.86$_{\text{5.54}}$ & 79.94$_{\text{4.21}}$ \\
\rowcolor{gray!10}
 & \ourmethod & 67.20$_{\text{7.58}}$ & 89.79$_{\text{6.01}}$ & 88.07$_{\text{10.46}}$ & 87.38$_{\text{7.80}}$ & 86.26$_{\text{5.63}}$ & 87.25$_{\text{4.87}}$ & 87.25$_{\text{3.94}}$ \\
\midrule
\multirow{3}{*}{ViT-B/16} & C.\ TALL & 94.29$_{\text{6.23}}$ & 90.11$_{\text{6.66}}$ & 85.00$_{\text{14.23}}$ & 80.43$_{\text{11.95}}$ & 76.11$_{\text{8.67}}$ & 74.95$_{\text{6.63}}$ & 71.71$_{\text{5.28}}$ \\
 & C.\ EMR & 94.29$_{\text{6.23}}$ & 91.36$_{\text{5.50}}$ & 88.03$_{\text{10.96}}$ & 86.59$_{\text{8.24}}$ & 84.19$_{\text{5.69}}$ & 84.69$_{\text{4.81}}$ & 83.97$_{\text{4.06}}$ \\
\rowcolor{gray!10}
 & \ourmethod & 74.14$_{\text{6.76}}$ & 92.32$_{\text{4.69}}$ & 90.31$_{\text{9.80}}$ & 89.66$_{\text{7.48}}$ & 88.50$_{\text{5.71}}$ & 89.44$_{\text{4.98}}$ & 89.34$_{\text{4.08}}$ \\
\midrule
\multirow{3}{*}{ViT-L/14} & C.\ TALL & 95.73$_{\text{5.44}}$ & 93.29$_{\text{3.91}}$ & 89.25$_{\text{9.99}}$ & 86.77$_{\text{8.56}}$ & 83.45$_{\text{6.88}}$ & 82.19$_{\text{6.25}}$ & 79.76$_{\text{5.81}}$ \\
 & C.\ EMR & 95.73$_{\text{5.44}}$ & 92.35$_{\text{4.94}}$ & 82.93$_{\text{13.28}}$ & 86.77$_{\text{7.90}}$ & 86.73$_{\text{4.78}}$ & 88.21$_{\text{4.35}}$ & 88.30$_{\text{3.51}}$ \\
\rowcolor{gray!10}
 & \ourmethod & 80.34$_{\text{8.84}}$ & 93.35$_{\text{3.77}}$ & 91.61$_{\text{9.31}}$ & 91.09$_{\text{7.17}}$ & 90.14$_{\text{5.58}}$ & 91.19$_{\text{4.86}}$ & 91.28$_{\text{4.10}}$ \\
\bottomrule
\end{tabularx}
\par\medskip
\begin{tabularx}{\linewidth}{ll*{7}{>{\centering\arraybackslash}X}}
\toprule
\textbf{Backbone} & \textbf{Method} & \textbf{8} & \textbf{9} & \textbf{10} & \textbf{11} & \textbf{12} & \textbf{13} & \textbf{14} \\
\midrule
\multirow{3}{*}{ViT-B/32} & C.\ TALL & 65.68$_{\text{4.15}}$ & 64.25$_{\text{3.26}}$ & 62.34$_{\text{2.46}}$ & 61.11$_{\text{2.87}}$ & 60.70$_{\text{2.97}}$ & 59.95$_{\text{3.31}}$ & 59.12$_{\text{3.04}}$ \\
 & C.\ EMR & 79.68$_{\text{4.12}}$ & 78.49$_{\text{3.80}}$ & 77.11$_{\text{2.57}}$ & 75.66$_{\text{2.54}}$ & 75.54$_{\text{2.02}}$ & 74.73$_{\text{1.72}}$ & 73.50$_{\text{1.20}}$ \\
\rowcolor{gray!10}
 & \ourmethod & 87.61$_{\text{3.74}}$ & 87.07$_{\text{3.39}}$ & 86.28$_{\text{2.72}}$ & 85.61$_{\text{3.01}}$ & 85.56$_{\text{2.12}}$ & 85.48$_{\text{1.57}}$ & 84.76$_{\text{0.25}}$ \\
\midrule
\multirow{3}{*}{ViT-B/16} & C.\ TALL & 70.01$_{\text{4.85}}$ & 68.34$_{\text{3.77}}$ & 66.22$_{\text{2.31}}$ & 64.97$_{\text{2.78}}$ & 64.85$_{\text{2.98}}$ & 64.21$_{\text{3.12}}$ & 63.40$_{\text{3.18}}$ \\
 & C.\ EMR & 83.86$_{\text{3.76}}$ & 83.00$_{\text{3.42}}$ & 81.83$_{\text{1.91}}$ & 80.80$_{\text{2.04}}$ & 80.93$_{\text{1.57}}$ & 80.73$_{\text{1.36}}$ & 79.86$_{\text{1.17}}$ \\
\rowcolor{gray!10}
 & \ourmethod & 89.72$_{\text{3.77}}$ & 89.23$_{\text{3.46}}$ & 88.44$_{\text{2.48}}$ & 87.91$_{\text{2.57}}$ & 87.94$_{\text{1.80}}$ & 88.08$_{\text{1.38}}$ & 87.55$_{\text{0.26}}$ \\
\midrule
\multirow{3}{*}{ViT-L/14} & C.\ TALL & 77.70$_{\text{5.16}}$ & 75.35$_{\text{4.29}}$ & 72.68$_{\text{3.20}}$ & 71.00$_{\text{2.27}}$ & 70.32$_{\text{2.92}}$ & 70.07$_{\text{3.13}}$ & 69.36$_{\text{2.59}}$ \\
 & C.\ EMR & 88.51$_{\text{3.31}}$ & 86.73$_{\text{4.67}}$ & 85.90$_{\text{3.32}}$ & 84.51$_{\text{3.55}}$ & 84.78$_{\text{2.79}}$ & 83.91$_{\text{3.54}}$ & 83.13$_{\text{2.74}}$ \\
\rowcolor{gray!10}
 & \ourmethod & 91.76$_{\text{3.77}}$ & 91.42$_{\text{3.39}}$ & 90.81$_{\text{2.37}}$ & 90.51$_{\text{2.23}}$ & 90.67$_{\text{1.55}}$ & 91.00$_{\text{1.27}}$ & 90.73$_{\text{0.16}}$ \\
\bottomrule
\end{tabularx}
\end{table*}

\begin{table*}[!t]
\centering
\caption{Average accuracy (\%) over all tasks seen after each arrival in the controlled comparisons at $K=20$. Subscripts denote sample standard deviations over ten task orderings.}
\label{tab:seqacc-K20}
\small
\setlength{\tabcolsep}{2.0pt}
\renewcommand{\arraystretch}{1.05}
\begin{tabularx}{\linewidth}{ll*{7}{>{\centering\arraybackslash}X}}
\toprule
\textbf{Backbone} & \textbf{Method} & \textbf{1} & \textbf{2} & \textbf{3} & \textbf{4} & \textbf{5} & \textbf{6} & \textbf{7} \\
\midrule
\multirow{3}{*}{ViT-B/32} & C.\ TALL & 87.79$_{\text{8.95}}$ & 83.08$_{\text{12.06}}$ & 78.23$_{\text{12.40}}$ & 74.30$_{\text{8.66}}$ & 70.50$_{\text{7.04}}$ & 68.21$_{\text{5.37}}$ & 66.44$_{\text{5.81}}$ \\
 & C.\ EMR & 87.79$_{\text{8.95}}$ & 85.18$_{\text{11.07}}$ & 84.14$_{\text{9.77}}$ & 81.68$_{\text{6.88}}$ & 81.57$_{\text{4.96}}$ & 80.84$_{\text{3.87}}$ & 80.31$_{\text{3.45}}$ \\
\rowcolor{gray!10}
 & \ourmethod & 66.52$_{\text{21.11}}$ & 86.92$_{\text{10.28}}$ & 87.69$_{\text{9.14}}$ & 85.78$_{\text{7.00}}$ & 87.09$_{\text{6.16}}$ & 87.73$_{\text{5.53}}$ & 88.64$_{\text{4.96}}$ \\
\midrule
\multirow{3}{*}{ViT-B/16} & C.\ TALL & 90.60$_{\text{7.11}}$ & 86.66$_{\text{11.49}}$ & 82.85$_{\text{10.90}}$ & 78.10$_{\text{8.31}}$ & 74.75$_{\text{7.47}}$ & 72.73$_{\text{6.12}}$ & 70.76$_{\text{6.92}}$ \\
 & C.\ EMR & 90.60$_{\text{7.11}}$ & 87.79$_{\text{10.89}}$ & 87.28$_{\text{9.11}}$ & 84.79$_{\text{6.90}}$ & 85.28$_{\text{5.44}}$ & 84.91$_{\text{4.10}}$ & 84.73$_{\text{3.61}}$ \\
\rowcolor{gray!10}
 & \ourmethod & 70.88$_{\text{20.72}}$ & 89.43$_{\text{10.12}}$ & 89.76$_{\text{8.57}}$ & 87.87$_{\text{6.92}}$ & 89.02$_{\text{5.93}}$ & 89.54$_{\text{5.38}}$ & 90.43$_{\text{4.72}}$ \\
\midrule
\multirow{3}{*}{ViT-L/14} & C.\ TALL & 93.29$_{\text{5.87}}$ & 90.45$_{\text{10.42}}$ & 88.36$_{\text{8.20}}$ & 84.63$_{\text{7.05}}$ & 81.91$_{\text{7.04}}$ & 79.32$_{\text{6.86}}$ & 77.05$_{\text{7.61}}$ \\
 & C.\ EMR & 93.29$_{\text{5.87}}$ & 89.46$_{\text{10.40}}$ & 86.95$_{\text{12.10}}$ & 86.56$_{\text{7.92}}$ & 87.69$_{\text{5.88}}$ & 88.04$_{\text{4.56}}$ & 88.43$_{\text{3.88}}$ \\
\rowcolor{gray!10}
 & \ourmethod & 76.57$_{\text{19.68}}$ & 91.02$_{\text{9.86}}$ & 91.58$_{\text{8.22}}$ & 90.06$_{\text{6.80}}$ & 91.12$_{\text{5.71}}$ & 91.66$_{\text{5.11}}$ & 92.41$_{\text{4.48}}$ \\
\bottomrule
\end{tabularx}
\par\medskip
\begin{tabularx}{\linewidth}{ll*{7}{>{\centering\arraybackslash}X}}
\toprule
\textbf{Backbone} & \textbf{Method} & \textbf{8} & \textbf{9} & \textbf{10} & \textbf{11} & \textbf{12} & \textbf{13} & \textbf{14} \\
\midrule
\multirow{3}{*}{ViT-B/32} & C.\ TALL & 65.38$_{\text{5.79}}$ & 64.92$_{\text{4.11}}$ & 64.26$_{\text{4.40}}$ & 63.77$_{\text{3.79}}$ & 62.82$_{\text{4.10}}$ & 62.30$_{\text{3.51}}$ & 62.44$_{\text{3.17}}$ \\
 & C.\ EMR & 79.19$_{\text{2.82}}$ & 78.79$_{\text{2.22}}$ & 77.57$_{\text{2.95}}$ & 77.17$_{\text{2.47}}$ & 75.66$_{\text{1.97}}$ & 74.47$_{\text{1.33}}$ & 74.01$_{\text{1.28}}$ \\
\rowcolor{gray!10}
 & \ourmethod & 88.00$_{\text{3.72}}$ & 88.26$_{\text{3.22}}$ & 87.92$_{\text{3.55}}$ & 87.79$_{\text{3.47}}$ & 86.42$_{\text{2.69}}$ & 85.98$_{\text{2.53}}$ & 85.96$_{\text{2.01}}$ \\
\midrule
\multirow{3}{*}{ViT-B/16} & C.\ TALL & 69.23$_{\text{6.88}}$ & 68.70$_{\text{4.99}}$ & 67.92$_{\text{5.06}}$ & 67.29$_{\text{3.23}}$ & 66.20$_{\text{3.24}}$ & 65.56$_{\text{2.85}}$ & 65.69$_{\text{2.46}}$ \\
 & C.\ EMR & 83.87$_{\text{3.12}}$ & 83.83$_{\text{2.57}}$ & 83.24$_{\text{2.78}}$ & 82.96$_{\text{2.44}}$ & 81.56$_{\text{1.90}}$ & 80.79$_{\text{1.06}}$ & 80.65$_{\text{1.13}}$ \\
\rowcolor{gray!10}
 & \ourmethod & 89.89$_{\text{3.67}}$ & 90.25$_{\text{3.09}}$ & 90.21$_{\text{3.05}}$ & 90.17$_{\text{3.03}}$ & 88.94$_{\text{2.31}}$ & 88.71$_{\text{2.28}}$ & 88.77$_{\text{1.94}}$ \\
\midrule
\multirow{3}{*}{ViT-L/14} & C.\ TALL & 75.12$_{\text{7.26}}$ & 74.03$_{\text{6.17}}$ & 72.81$_{\text{5.97}}$ & 72.04$_{\text{4.53}}$ & 70.88$_{\text{4.23}}$ & 70.01$_{\text{3.45}}$ & 70.36$_{\text{2.93}}$ \\
 & C.\ EMR & 88.12$_{\text{3.00}}$ & 88.19$_{\text{2.51}}$ & 88.02$_{\text{2.36}}$ & 87.91$_{\text{1.93}}$ & 87.03$_{\text{1.59}}$ & 86.06$_{\text{2.19}}$ & 84.43$_{\text{2.60}}$ \\
\rowcolor{gray!10}
 & \ourmethod & 91.95$_{\text{3.56}}$ & 92.34$_{\text{2.99}}$ & 92.50$_{\text{2.69}}$ & 92.63$_{\text{2.58}}$ & 91.83$_{\text{2.05}}$ & 91.89$_{\text{1.99}}$ & 92.12$_{\text{1.74}}$ \\
\bottomrule
\end{tabularx}
\par\medskip
\begin{tabularx}{\linewidth}{ll*{6}{>{\centering\arraybackslash}X}}
\toprule
\textbf{Backbone} & \textbf{Method} & \textbf{15} & \textbf{16} & \textbf{17} & \textbf{18} & \textbf{19} & \textbf{20} \\
\midrule
\multirow{3}{*}{ViT-B/32} & C.\ TALL & 61.93$_{\text{3.34}}$ & 61.37$_{\text{4.02}}$ & 61.81$_{\text{3.53}}$ & 61.11$_{\text{4.74}}$ & 60.93$_{\text{4.63}}$ & 61.13$_{\text{4.55}}$ \\
 & C.\ EMR & 73.40$_{\text{1.61}}$ & 72.46$_{\text{2.07}}$ & 72.53$_{\text{1.61}}$ & 71.52$_{\text{1.69}}$ & 70.82$_{\text{1.41}}$ & 70.22$_{\text{1.59}}$ \\
\rowcolor{gray!10}
 & \ourmethod & 85.51$_{\text{1.47}}$ & 84.75$_{\text{1.33}}$ & 84.67$_{\text{1.04}}$ & 84.29$_{\text{0.93}}$ & 83.56$_{\text{0.82}}$ & 83.05$_{\text{0.43}}$ \\
\midrule
\multirow{3}{*}{ViT-B/16} & C.\ TALL & 65.26$_{\text{2.94}}$ & 64.57$_{\text{3.62}}$ & 65.02$_{\text{3.37}}$ & 64.48$_{\text{4.45}}$ & 64.33$_{\text{4.43}}$ & 64.64$_{\text{4.46}}$ \\
 & C.\ EMR & 80.04$_{\text{1.99}}$ & 79.01$_{\text{2.21}}$ & 79.08$_{\text{1.81}}$ & 78.46$_{\text{1.80}}$ & 77.80$_{\text{1.65}}$ & 77.46$_{\text{1.75}}$ \\
\rowcolor{gray!10}
 & \ourmethod & 88.32$_{\text{1.55}}$ & 87.53$_{\text{1.10}}$ & 87.46$_{\text{0.88}}$ & 87.23$_{\text{0.87}}$ & 86.55$_{\text{0.76}}$ & 86.16$_{\text{0.52}}$ \\
\midrule
\multirow{3}{*}{ViT-L/14} & C.\ TALL & 69.49$_{\text{2.92}}$ & 68.72$_{\text{2.59}}$ & 68.88$_{\text{2.51}}$ & 68.56$_{\text{2.95}}$ & 68.25$_{\text{3.23}}$ & 68.28$_{\text{3.62}}$ \\
 & C.\ EMR & 84.11$_{\text{2.51}}$ & 83.54$_{\text{3.03}}$ & 83.59$_{\text{2.78}}$ & 82.96$_{\text{2.72}}$ & 82.20$_{\text{1.88}}$ & 81.79$_{\text{1.33}}$ \\
\rowcolor{gray!10}
 & \ourmethod & 91.85$_{\text{1.47}}$ & 91.24$_{\text{0.98}}$ & 91.30$_{\text{0.77}}$ & 91.35$_{\text{0.80}}$ & 90.95$_{\text{0.32}}$ & 90.88$_{\text{0.21}}$ \\
\bottomrule
\end{tabularx}
\end{table*}

\section{Discussion}\label{app:discussion}

\paragraph{Continual model merging and continual learning.}
In continual learning, a model is updated using data from successive
tasks. In continual model merging, each arrival is a fine-tuned model.
Even without further training, the accuracy of an early task can
decrease as later models are merged.

\paragraph{Task oblivion.}
In continual Merging-then-Reconstruction, a task-specific component
is estimated for the shared component available at arrival.
As later merges change the shared component, the two may no longer
reconstruct the original task vector.

In \ourmethod, the state matrix stores the coordinates of each task
vector in the current principal subspaces.
\Cref{app:unaligned-state} gives a condition under which reusing
the same coordinates in later bases cannot improve the reconstruction
error. By updating these coordinates, \ourmethod\ obtains the closest
representation of the previously retained component in the new
subspaces. \Cref{app:transport-bound} bounds the difference between
this sequential reconstruction and the direct projection of the
original task vector.

\paragraph{Data-free reconstruction.}
Single-model methods use one merged model for all tasks.
Given a task identity, \ourmethod\ reconstructs the corresponding
model from the shared component and the stored task-specific
components. Both the isotropic calibration and the layer-wise
least-squares fit use only the retained parameter statistics.
Thus, reconstruction requires neither task data nor test-time
optimization.

\section{Limitations}\label{app:limitations}

\paragraph{Common initialization and architecture.}
The task-vector construction assumes that all task-specific models within a
stream share the same pretrained initialization and parameter architecture.
The method does not directly align heterogeneous architectures or
independently pretrained checkpoints.

\paragraph{Fixed rank allocation.}
For each eligible matrix, \ourmethod\ determines the rank from
$\bm S_2^{(c)}$ and fixes it thereafter. This keeps the state
dimensions constant, but the first two tasks may not reflect the
rank requirements of later tasks in a heterogeneous stream.

\paragraph{Spectral-separation regime.}
The sequential error bound requires a positive separation around the
retained rank. When singular values are nearly tied at the truncation
boundary, the principal subspaces can rotate substantially and the bound
becomes loose.

\paragraph{Low-rank reconstruction.}
The state matrix represents only the component retained by the current
rank-$r$ subspaces. The MLP residual recovers part of the omitted component,
but it is also truncated and fixed at arrival. Tasks whose discriminative
updates lie outside both retained components may remain difficult.

\paragraph{Variation across tasks.}
In the controlled comparisons at $K=20$, \ourmethod\ attains
$40.3\%$, $39.3\%$, and $44.9\%$ on FER2013 across the three
backbones. On ViT-B/16 and ViT-L/14, FER2013 is the only task
on which Continual EMR-Merging outperforms \ourmethod.
One direction for future work is to adapt the residual rank to
individual tasks.

\paragraph{Storage grows with the number of tasks.}
The cumulative matrix and current subspaces are shared, but every task adds
a state matrix and, for MLP layers, residual factors. Once the ranks
are fixed, storage grows linearly with the number of tasks.

\section{Broader Impacts}\label{app:impacts}

Data-free continual model merging allows practitioners to incorporate
new task-specific models without collecting their training data or
retaining a full checkpoint for each task. This can reduce storage
and data-sharing requirements. Since a merged model can inherit
errors and biases from its constituent models, its accuracy, fairness,
and safety should be evaluated on the intended tasks and populations.

\end{document}